\documentclass[11pt]{article}

\usepackage[preprint]{acl}

\usepackage{times}
\usepackage{latexsym}

\usepackage[T1]{fontenc}

\usepackage[utf8]{inputenc}
\usepackage{amsmath}

\usepackage{microtype}

\usepackage{inconsolata}

\usepackage{graphicx}
\usepackage{multirow}
\usepackage{booktabs}
\usepackage{subcaption}
\usepackage{algorithm}
\usepackage{algpseudocode}
\usepackage{xcolor}
\usepackage{soul}
\sethlcolor{yellow}
\usepackage{tcolorbox}
\tcbuselibrary{skins,breakable}

\newtcolorbox{aclpromptbox}[1]{
    colback=black!1,
    colframe=black!35,
    colbacktitle=black!6,
    coltitle=black,
    fonttitle=\normalsize\bfseries,
    fontupper=\normalsize,
    boxrule=0.4pt,
    sharp corners,
    left=8pt,
    right=8pt,
    top=6pt,
    bottom=6pt,
    toptitle=4pt,
    bottomtitle=4pt,
    before skip=6pt,
    after skip=6pt,
    title={#1}
}

\title{STextGrad: Stable TextGrad for Open-Ended Generation via Textual Gradient Magnitudes and Batch Gradient Accumulation}

\author{
\textbf{Bo Yang}\textsuperscript{1}, \textbf{Christopher Malon}\textsuperscript{1, 2}, \textbf{Bing Bai}\textsuperscript{2}, \\
 \textbf{Konosuke Temmei}\textsuperscript{1}, \textbf{Masahiro Kubo}\textsuperscript{1}, \textbf{Martin Renqiang Min}\textsuperscript{2}\\                                                         
\textsuperscript{1}NEC Corporation, Tokyo, Japan \\
\textsuperscript{2}NEC Laboratories America, Princeton, NJ, USA \\
\texttt{bo-yang@nec.com, christopher.malon@nec.com}}

\begin{document}
\maketitle
\begin{abstract}
TextGrad \citep{yuksekgonulTextGradAutomaticDifferentiation2024} casts prompt optimization as a textual analogue of stochastic gradient descent, and reports strong results under mini-batch optimization on tasks such as question answering and code generation.
However, when TextGrad is applied to open-ended text generation with small batch sizes, we observe unstable optimization dynamics, particularly witnessed by the prompt length.
A larger batch size may mitigate this instability, but may fail to accumulate the gradient feedback across the many examples for optimal reward.
To address these issues, we propose Stable TextGrad (\textbf{\emph{STextGrad}}), which leverages \emph{gradient magnitudes} and \emph{batch gradient accumulation} to prioritize the most significant textual feedback during optimization.
On medical text simplification (Med-EASi) and clinical text summarization
(MIMIC-CXR and MIMIC-III) with batch size 100, STextGrad outperforms
vanilla TextGrad and competitive prompt optimization baselines on various
metrics including SARI, {F\textsubscript{1}}CheXbert, and {F\textsubscript{1}}RadGraph, respectively.
\end{abstract}

\begin{figure*}[t]
    \centering
    \includegraphics[width=\linewidth]{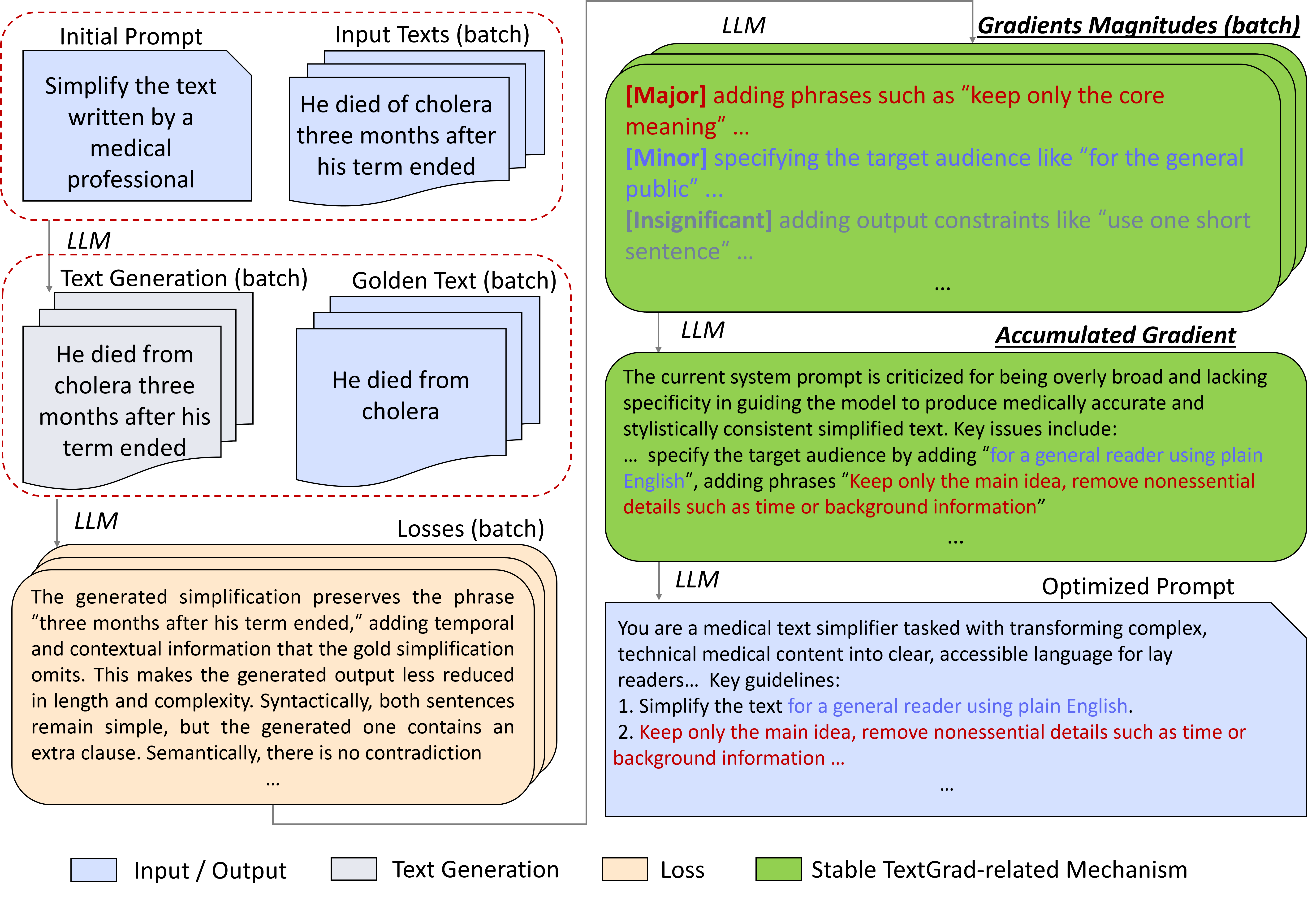}
    \caption{Overview of the proposed prompt optimization for text generation with textual gradient magnitudes and batch gradient accumulation. This example illustrates the proposed method conducted on the \textbf{Med-EASi} data for text simplification task.}
    \label{fig:framework}
\end{figure*}

\section{Introduction}

The ability of large language models (LLMs) to follow natural language instructions has made prompting a primary interface for adapting pretrained models to downstream applications without updating model parameters. 
Compared with conventional fine-tuning, prompt engineering may require significantly fewer computational resources while maintaining strong generalization ability, making it an attractive solution in both academic research and industrial deployment \citep{ramnathSystematicSurveyAutomatic2025a, liuComprehensiveTaxonomyPrompt2025}.
Furthermore, prompt engineering is an option even when there is no access to the weights of a model.

Because manually designing effective prompts can be a challenging and labor-intensive process, automatic prompt optimization has emerged as a promising research direction and has witnessed significant progress in recent years.
Search-based methods, represented by OPRO \citep{yangLargeLanguageModels2024}, COPRO \citep{khattabDSPyCompilingDeclarative2023}, MIPRO \citep{opsahl-ongOptimizingInstructionsDemonstrations2024}, MIPROv2 \citep{khattabDSPyCompilingDeclarative2023}, and GEPA \citep{agrawalGEPAReflectivePrompt2026} optimize instruction prompts by selecting the best-performing prompts over candidate prompts.
Gradient-inspired methods, such as  ProTeGi \citep{pryzantAutomaticPromptOptimization2023}, TextGrad \citep{yuksekgonulTextGradAutomaticDifferentiation2024}  and TSGD-M \citep{dingScalingTextualGradients2026}, interpret natural language feedback as textual gradients and iteratively revise prompts according to optimization principles analogous to gradient descent.
More related works could be found in Appendix~\ref{sec:related_works}.

The core idea of ProTeGi and TextGrad is to recognize and exploit an analogy between the machine learning process of stochastic gradient descent and a possible backpropagation-like process for updating the prompts in a chain of modules that call LLMs.  
A textual loss, rather than a number, describes what is wrong with an output, and a textual gradient, rather than a numerical gradient, describes a change to a module or an input that would improve the loss.

Recently, \citet{dingScalingTextualGradients2026} observed that as TextGrad updates progress, the test accuracy may have high variance, and proposed a concept of momentum
to make the prompt updates more stable.
In this paper, we seek both to reduce the variance and improve the loss by deepening more aspects of the TextGrad analogy.
First, we recognize that the prompt update suggestions that serve as text gradients are only like directions of a gradient vector, and do not specify how far to take the update or how to prioritize it, like the magnitude of a vector would.  
In our work, we require the gradient computation to output magnitudes as well as directions.
Second, we observe that TextGrad's summation of gradient vectors in a mini-batch does not reduce them, as a true accumulation would: because it is implemented as concatenation, each individual feedback is considered by the prompt optimizer.
\footnote{Although this is default behavior, we give vanilla TextGrad a non-magnitude-aware hierarchial reduction function in our experiments, so that large batches may be accomodated even when gradients overflow the context limit.}

By accumulating them with a magnitude-aware summarization function instead, the overall prompt update can make simpler, more coherent suggestions, considering importance through either frequency or gradient magnitude.
This makes mini-batching a more useful way of stabilizing the updates.

Prompt optimization has often been studied for tasks with objective right answers, such as classification, reasoning, code generation, and question answering
\citep{shinnReflexionLanguageAgents2023, pryzantAutomaticPromptOptimization2023, yangLargeLanguageModels2024, yuksekgonulTextGradAutomaticDifferentiation2024}.
However, in those tasks, a suitably strong model might be able to produce a good answer without a carefully designed prompt.  
Indeed, for MATH \citep{hendrycksMeasuringMathematicalProblem2021}, \citet{dingScalingTextualGradients2026} observe that test performance plateaus after prompt optimization with a couple hundred examples, suggesting that extra examples may have little to teach.
Applying prompt optimization to subjective, open-ended generation tasks is perhaps more interesting, because the prompt affords an opportunity to impart tacit knowledge about the desired output style, something that cannot be known without observation of target texts.
In particular, we focus on medical text simplification and summarization tasks. 
Good prompts might explain what and how to simplify, what kinds of terms are confusing, and what information is considered essential.

Our contributions are summarized as follows:

\begin{enumerate}
\item We introduce gradient magnitudes into textual gradients and implement a magnitude-aware accumulation function, revising the TextGrad framework as {\bf \emph{Stable TextGrad} (STextGrad)}.

\item Focusing on medical text simplification and summarization tasks, we show that the Stable TextGrad framework at a large batch size improves natural language generation metrics and clinical efficacy metrics (for radiology) or SARI score (for simplification).

\item On Med-EASi, increasing the batch size from 16 to 100 reduces prompt-length fluctuation for both vanilla TextGrad and STextGrad.

\item We package STextGrad so that researchers can use magnitude-aware gradient accumulation in their own prompt optimization workflows. We will release the source code on GitHub.\footnote{\url{https://github.com/NEC-BMR-DHP/Stable-TextGrad}}
\end{enumerate}

\section{Methodology}

We propose a magnitude-aware batch optimizer for TextGrad that refines a natural-language prompt $\theta$ while keeping the generation model $f_{\mathrm{LLM}}$ fixed.
Given a training set $\mathcal{D}$ of input--reference pairs, we collect feedback over mini-batches $\mathcal{B}$ of size $N$ and perform one prompt update per batch.
\autoref{fig:framework} illustrates the workflow.
The detailed formulation of the proposed magnitude-aware batch optimization is provided in Appendix~\ref{method_formulation}.

\paragraph{Textual gradient and magnitude generation.}
At iteration $t$, the generation model produces an output $y_i$ for each input $x_i$ using the current prompt $\theta^{(t)}$.
An LLM-based evaluator $\mathcal{L}$ compares the output with its reference $\hat{y}_i$ in the context of the input, yielding a textual loss $\mathcal{L}_i$ that describes discrepancies.
The feedback model $f_{\mathrm{TG}}$ converts this evaluation into a textual gradient $g_i$: actionable suggestions for improving the prompt.
In Stable TextGrad, $f_{\mathrm{TG}}$ additionally returns a {\em magnitude} $m_i$: the importance of $g_i$ as {\em major}, {\em minor}, or {\em insignificant}.
Vanilla TextGrad returns only $g_i$, essentially specifying a direction
but not its magnitude.
The prompt remains unchanged until feedback has been collected for all examples in $\mathcal{B}$.

\paragraph{Magnitude-aware batch accumulation.}
Let $\mathcal{G}$ and $\mathcal{M}$ denote the batch collections of textual gradients and their magnitude labels, respectively.
Stable TextGrad uses an LLM-based summarizer $f_{\mathrm{sum}}$ to consolidate these collections into batch feedback $g_{\mathrm{summary}}$, specifically considering the magnitude and frequency of the feedback.
Compared to updating with concatenated gradients, this step provides a concise batch-level optimization direction.

\paragraph{Prompt refinement.}
The LLM-based update operator $f_{\mathrm{update}}$ revises $\theta^{(t)}$ using $g_{\mathrm{summary}}$ to obtain the next prompt $\theta^{(t+1)}$.
We repeat this process for a budget of $T$ mini-batch updates and return the final prompt $\theta^{(T)}$.
This procedure is designed to limit noisy updates and redundant instruction accumulation without changing the underlying generation model.

\section{Experiments}
The detailed description of the experimental settings is provided in Appendix~\ref{appendix:experiment-settings}.

We evaluate the proposed optimizer on the medical text simplification task using the whole Med-EASi \citep{basuMedEASiFinelyAnnotated2023b} dataset, and summarization task using a subset of the MIMIC-CXR summarization and MIMIC-III summarization datasets \citep{delbrouckOverviewRadSum23Shared2023} for rapid experimentation.

We use Qwen3-32B \citep{yangQwen3TechnicalReport2025} on all three datasets.
The MIMIC evaluations and the Med-EASi analyses of prompt length, batch size, validation scores, and token costs use three random seeds.
For the Med-EASi generation metrics at batch size 100, we use six trials.
To test whether the simplification results hold with a second backbone, we also evaluate MedGemma-27B-Text-IT \citep{sellergrenMedGemmaTechnicalReport2026} on Med-EASi at batch size 100, with five trials per method.

\begin{table*}[t]
\centering
\small
\setlength{\tabcolsep}{3pt}
\resizebox{0.9\textwidth}{!}{
\begin{tabular}{l*{6}{c}}
\toprule
\multirow{2}{*}{\textbf{Method}}
& \textbf{Med-EASi}
& \multicolumn{3}{c}{\textbf{MIMIC-CXR Summarization}}
& \multicolumn{2}{c}{\textbf{MIMIC-III Summarization}} \\
\cmidrule(lr){2-2}\cmidrule(lr){3-5}\cmidrule(lr){6-7}
& \textbf{SARI$\uparrow$}
& \textbf{ROUGE-L$\uparrow$}
& \textbf{{F\textsubscript{1}}cheXbert$\uparrow$}
& \textbf{{F\textsubscript{1}}RadGraph$\uparrow$}
& \textbf{ROUGE-L$\uparrow$}
& \textbf{{F\textsubscript{1}}RadGraph$\uparrow$} \\

\midrule
Initial Prompt
& 39.11
& 19.17 & 65.64 & 18.81
& 16.21 & 19.96 \\

COPRO
& 39.23
& 19.35 & 66.06 & 19.21
& 19.04 & 20.01 \\

MIPROv2
& 39.00
& 13.07 & 60.99 & 16.87
& 18.93 & 21.85 \\

GEPA
& 40.25
& 25.80 & 66.25 & 25.50
& 21.40 & 25.31 \\

TSGD-M
& 40.15
& 25.66 & 66.46 & 25.32
& 20.58 & 23.48 \\

Vanilla TextGrad
& 39.99
& 25.93 & 66.88 & 25.63
& 21.38 & 24.33 \\

\midrule

STextGrad w/o GM
& 40.88
& 26.04 & 66.88 & 25.70
& 20.33 & 21.74 \\

STextGrad
& \textbf{42.83}
& \textbf{26.14} & \textbf{67.30} & \textbf{25.81}
& \textbf{22.05} & \textbf{25.77} \\

\bottomrule
\end{tabular}
}

\caption{
Performance comparison on the \textbf{Med-EASi}, \textbf{MIMIC-CXR Sum}, and \textbf{MIMIC-III Sum} datasets using large language model \textbf{Qwen3-32B}.
All methods use the same \textbf{batch size = 100} and optimization \textbf{epoch size = 1}.
All scores are reported on a 0--100 scale, averaged over six trials for Med-EASi and three trials for MIMIC-CXR and MIMIC-III.
}

\label{tab:main_results}
\end{table*}


Our main experiments compare STextGrad against a manual unoptimized
prompt, vanilla TextGrad, COPRO \citep{khattabDSPyCompilingDeclarative2023}, MIPROv2 \citep{khattabDSPyCompilingDeclarative2023}, GEPA \citep{agrawalGEPAReflectivePrompt2026}, and TSGD-M \citep{dingScalingTextualGradients2026}.
\autoref{tab:main_results} also includes an ablation that omits gradient magnitude estimation (w/o GM).
On Med-EASi, we additionally test whether the magnitude labels are informative by randomly reassigning them rather than removing them (\autoref{tab:extension_medeasi}).

\begin{figure}[t]
    \centering
    \includegraphics[width=\linewidth]{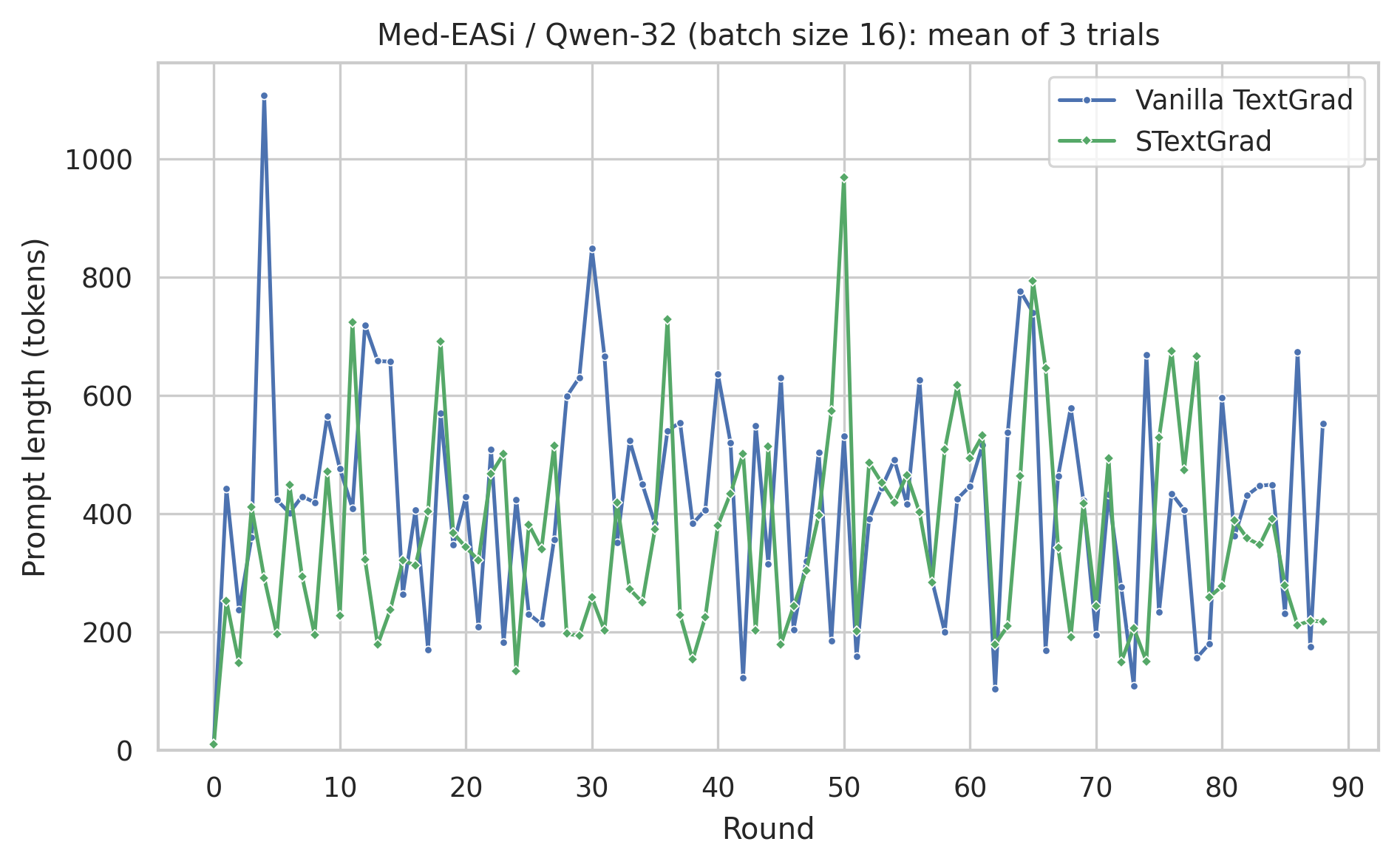}
    \caption{Evolution of prompt length on \textbf{Med-EASi} using \textbf{Qwen3-32B} with \textbf{batch size = 16}. Mean prompt lengths (in tokens) over 3 trials are shown for vanilla TextGrad and STextGrad.}
    \label{fig:batch_16_prompt_length_diff_mean}
\end{figure}

\section{Results}


\begin{figure}[t]
    \centering
    \includegraphics[width=\linewidth]{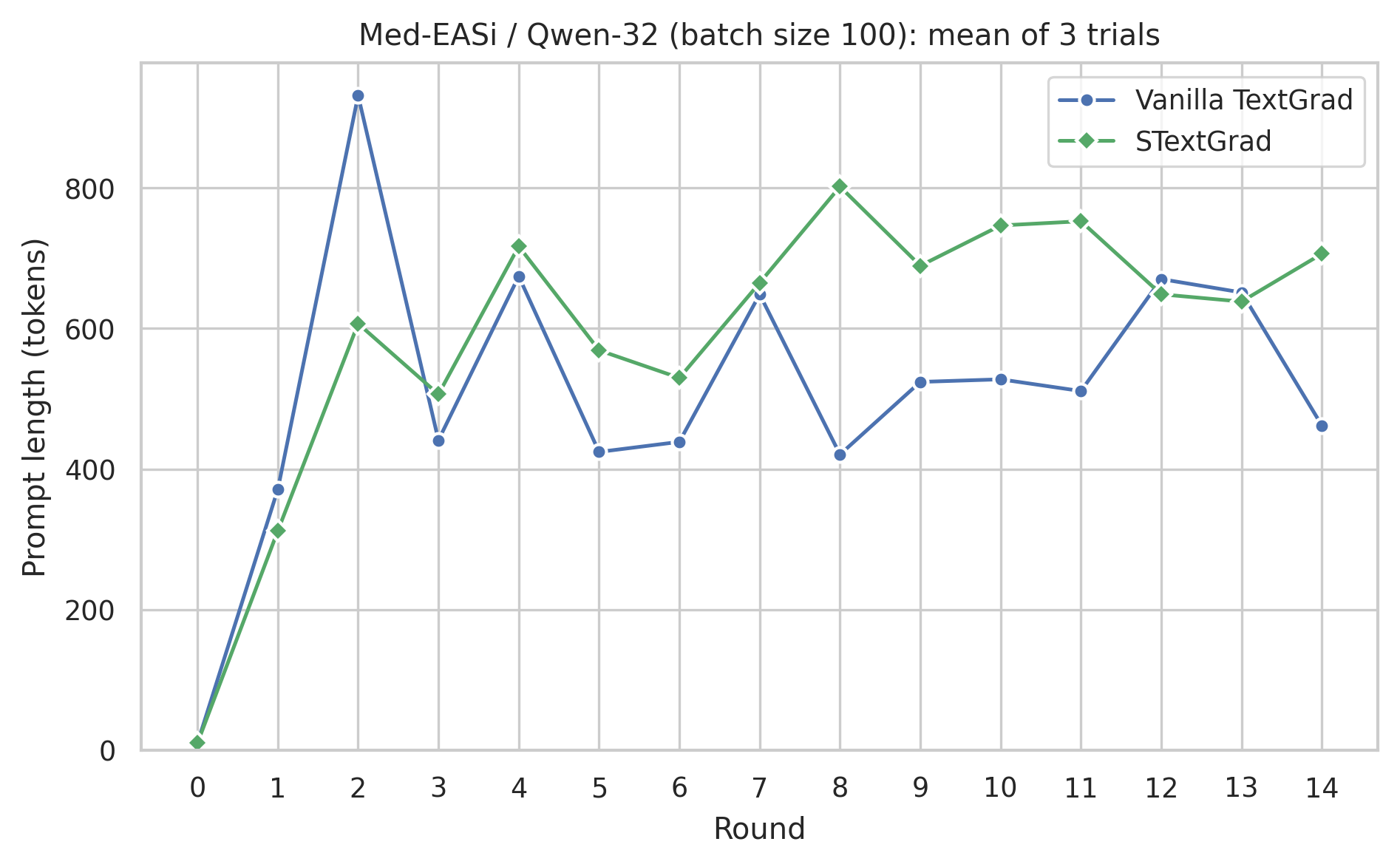}
    \caption{Evolution of prompt length on \textbf{Med-EASi} using \textbf{Qwen3-32B} with \textbf{batch size = 100}. Mean prompt lengths (in tokens) over 3 trials are shown for vanilla TextGrad and STextGrad.}
    \label{fig:prompt_length_diff_mean}
\end{figure}

\begin{figure}[t]
    \centering
    \includegraphics[width=\linewidth]{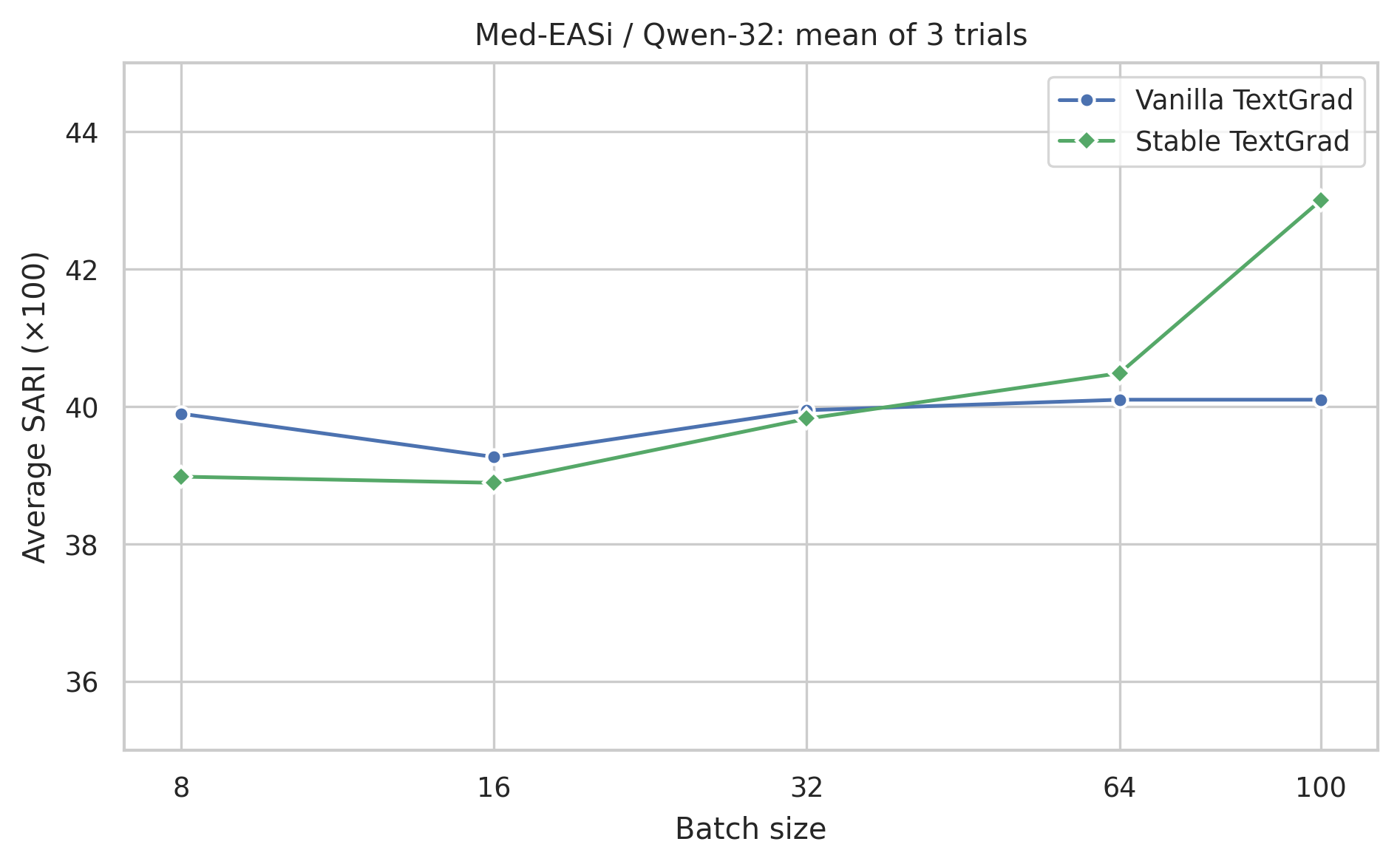}
    \caption{Effect of batch size on \textbf{Med-EASi} using \textbf{Qwen3-32B}. Mean SARI scores (scores $\times 100$) over 3 trials are shown for vanilla TextGrad and STextGrad.}
    \label{fig:batch_compare_mean}
\end{figure}

\paragraph{Quantifying prompt-length fluctuation.}
\mbox{\hyperref[fig:batch_16_prompt_length_diff_mean]{Figures~\ref*{fig:batch_16_prompt_length_diff_mean}}} and~\ref{fig:prompt_length_diff_mean} show mean prompt lengths on Med-EASi at batch sizes 16 and 100, respectively.
To measure changes within each run, let $L_t$ be the prompt length in tokens after update $t$. We exclude the 10-token seed prompt and compare consecutive updated prompts using the absolute log-ratio $r_t = \lvert\ln(L_t/L_{t-1})\rvert$ for $t \geq 2$.
For each method and batch size, $F$ is the mean of $r_t$ over all such steps across the three runs.
STextGrad has lower prompt-length fluctuation than vanilla TextGrad at both batch sizes (\autoref{tab:prompt_length_fluctuation}): $F$ is 0.48 versus 0.59 at batch size 16 and 0.29 versus 0.48 at batch size 100.

\begin{table}[t]
\centering
\small
\begin{tabular}{@{}llr@{}}
\toprule
\textbf{Batch} & \textbf{Method} & \textbf{$F$ [95\% CI]} \\
\midrule
16 & Vanilla TextGrad & 0.59 [0.49, 0.69] \\
16 & STextGrad & 0.48 [0.43, 0.54] \\
\midrule
100 & Vanilla TextGrad & 0.48 [0.38, 0.59] \\
100 & STextGrad & \textbf{0.29} [0.23, 0.35] \\
\bottomrule
\end{tabular}
\caption{Prompt-length fluctuation on Med-EASi with Qwen3-32B. Lower $F$ indicates more stable prompt lengths.}
\label{tab:prompt_length_fluctuation}
\end{table}

\paragraph{Batch size.}
\autoref{fig:batch_compare_mean} further shows that batch size 100
allows STextGrad to achieve higher SARI score than vanilla TextGrad.
Batch size appears to have no effect on vanilla TextGrad's score, but
STextGrad gets a steady increase up to size 100.

\paragraph{Performance versus baselines.}
With Qwen3-32B, on each task, STextGrad has the highest mean in the metrics of \autoref{tab:main_results}, including the SARI simplification metric on Med-EASi
and the {F\textsubscript{1}}CheXbert and {F\textsubscript{1}}RadGraph clinical
efficacy metrics on the MIMIC-CXR and MIMIC-III summarization tasks.
Focusing on Med-EASi, we ran a total of six trials and also computed
BLEU, METEOR, and BERTScore in \autoref{tab:extension_medeasi}, where
a two-sided comparison with Welch's $t$-test established STextGrad's
superiority at unadjusted $p<0.05$ against all six baselines in SARI and BLEU,
and every baseline except TSGD-M in METEOR (Table \autoref{tab:medeasi_welch}).

\paragraph{Gradient magnitudes.}
To establish the significance of the gradient magnitudes, we ran an
ablation where magnitude information is stripped, but also (on Med-EASi)
a ``shuffled tag'' version where magnitudes were attached at random rather
than being estimated (details in Appendix~\ref{appendix:baselines}).
All means for STextGrad in \autoref{tab:main_results} are better than the no-magnitude
ablation, and at the same significance level, estimated gradient magnitudes
have a benefit over shuffled ones for SARI and BLEU (\autoref{tab:extension_medeasi} and \autoref{tab:medeasi_welch}).

\paragraph{Other results.}
Appendix~\ref{extension-experiments} reports the full scores and their variability and tracks validation performance during optimization.
In the three-trial Med-EASi cost analysis, STextGrad used 7.7M tokens per run on average versus 11.4M for vanilla TextGrad; neither spent tokens on validation-based prompt selection (\autoref{tab:medeasi_token_costs}).
We also tested MedGemma-27B-Text-IT \citep{sellergrenMedGemmaTechnicalReport2026}
on Med-EASi and confirmed gains in the mean of SARI and BLEU over all the
baselines, but standard deviations are higher than for Qwen3-32B (\autoref{tab:medgemma_medeasi}).

The qualitative examples of optimized prompts in Appendix~\ref{sec:qualitative} suggest that STextGrad may better consolidate feedback and avoid instance-specific advice.

\section{Conclusion}

In this paper, we proposed a magnitude-aware batch gradient accumulation framework for prompt optimization based on TextGrad.  
The proposed method estimates the relative importance of individual textual gradients and performs magnitude-aware aggregation before updating the prompt. 
When a large batch is used, this design enables the optimization process to emphasize more informative feedback while reducing the influence of less important optimization signals.
Using batch size 100, we obtained higher means on metrics including SARI, {F\textsubscript{1}}CheXbert, and {F\textsubscript{1}}RadGraph scores respectively on Med-EASi,
MIMIC-CXR, and MIMIC-III with STextGrad than any baseline.
For Med-EASi, we observed gains in SARI and BLEU with MedGemma-27B-Text-IT
as well.

Gradient magnitude and batch accumulation are only two ideas that could help
complete the analogy between textual gradients and stochastic gradient descent in machine learning.  
Research translating the concept of learning rate and momentum \citep{dingScalingTextualGradients2026} provides other fruitful paths to improve the basic framework and scale to bigger datasets, orthogonal to our contribution.
We leave combining the techniques to future work.

\section*{Limitations}

The LLM context limit could remain a barrier to using very large batches.
On the other hand, if too many examples are included in a batch, a single gradient accumulation may fail to update the prompt according to some suggestions which would be seen without the accumulation.
We expect that the optimal batch size is data dependent and we defer its study to future work.

Following the vanilla TextGrad framework, Stable TextGrad's gradient (including gradient magnitude) and batch accumulation prompts are written in English and were tested only on English text.  
However, writing similar prompts in other languages should be straightforward.

Although TextGrad can be used to chain several modules together,
we have studied the case of a single module.


\section*{Acknowledgements}

We used GPT 6.1 to polish the paper draft and Claude Opus 5.5 for code checking and rewriting assistance.

\clearpage
\bibliography{custom}

\appendix

\section{Related Works}
\label{sec:related_works}

\subsection{Prompt Engineering and Automatic Prompt Optimization}

Prompt engineering has emerged as a fundamental technique for adapting large language models to downstream tasks without parameter updates. 
Early studies showed that carefully designed task instructions, natural language prompts, and in-context demonstrations can substantially improve model performance across a wide range of NLP tasks \citep{brownLanguageModelsAre2020a, gaoMakingPretrainedLanguage2021, liuPretrainPromptPredict2023a, reynoldsPromptProgrammingLarge2021, weiChainofthoughtPromptingElicits2022}.
Subsequent work introduced increasingly sophisticated prompting strategies, including Chain-of-Thought prompting \citep{weiChainofthoughtPromptingElicits2022}, Self-Consistency decoding \citep{wangSelfConsistencyImprovesChain2023}, Least-to-Most prompting \citep{zhouLeasttoMostPromptingEnables2023}, Tree-of-Thought \citep{yaoTreeThoughtsDeliberate2023}, and Graph-of-Thought \citep{bestaGraphThoughtsSolving2024}, demonstrating that prompt design plays a critical role in eliciting the latent reasoning capabilities of large language models.

Unlike parameter-efficient fine-tuning (PEFT) approaches, such as adapter tuning \citep{houlsbyParameterEfficientTransferLearning2019}, prefix tuning \citep{liPrefixTuningOptimizingContinuous2021}, prompt tuning \citep{lesterPowerScaleParameterEfficient2021}, and LoRA \citep{huLoRALowRankAdaptation2021}, prompt optimization directly optimizes the natural language prompt while keeping the underlying LLM completely unchanged.
This training-free characteristic makes prompt optimization particularly attractive for proprietary instruction-tuned LLMs, such as GPT-4 \citep{openaiGPT4TechnicalReport2024}, Claude \citep{Claude3Model}, and Gemini \citep{teamGemini15Unlocking2024}, which are typically accessible only through API-based interfaces.

\subsection{Search-based Prompt Optimization}

One line of research formulates prompt optimization as a discrete search problem. These approaches iteratively generate candidate prompts through editing, rewriting, beam search, evolutionary operators, or Bayesian optimization, and select improved prompts according to downstream task performance.

Early work such as AutoPrompt \citep{shinAutoPromptElicitingKnowledge2020} automatically discovers discrete trigger tokens for masked language models using gradient-guided search, demonstrating that effective prompts can be learned without manual engineering. 
Later, Automatic Prompt Engineer (APE) \citep{pryzantAutomaticPromptOptimization2023} proposed using LLMs themselves to generate and evaluate instruction candidates, framing prompt optimization as a natural-language search problem. 
OPRO \citep{yangLargeLanguageModels2024} further casts prompt optimization as an optimization process performed entirely by LLMs, where the model iteratively proposes improved prompts based on previous optimization trajectories. 
Evolutionary methods, such as EvoPrompt \citep{guoConnectingLargeLanguage2024a}, introduce mutation and crossover operators to improve exploration of the prompt space, while Bayesian optimization methods explicitly model prompt quality to balance exploration and exploitation.

DSPy's MIPROv2 \citep{khattabDSPyCompilingDeclarative2023} represents one of the most influential search-based optimization frameworks. 
Rather than searching arbitrary prompts, MIPROv2 jointly optimizes instruction prompts and in-context demonstrations using Bayesian optimization over a structured search space. 
By evaluating multiple prompt candidates on minibatches, it substantially improves optimization efficiency while maintaining strong generalization across tasks.

Despite their effectiveness and model-agnostic nature, search-based methods typically rely on evaluating numerous candidate prompts, leading to substantial inference costs as the search space grows. 
These limitations have motivated a complementary line of research that treats prompt optimization as an iterative gradient-guided refinement process, where optimization is driven by textual feedback rather than exhaustive candidate search.

\subsection{Gradient-inspired Prompt Optimization}

Inspired by gradient descent in continuous optimization, another line of research seeks to optimize prompts using gradient-like feedback expressed in natural language rather than numerical derivatives.

ProTeGi \citep{pryzantAutomaticPromptOptimization2023} first introduced the concept of textual gradients, where an LLM generates natural-language critiques that describe how a prompt should be improved. 
Rather than computing numerical gradients, ProTeGi interprets these critiques as optimization directions and updates prompts through beam search over edited candidates.

TextGrad \citep{yuksekgonulTextGradAutomaticDifferentiation2024} generalizes this idea into a unified optimization framework for textual variables. 
It models natural-language feedback as gradients and defines optimization operators analogous to forward propagation, backward propagation, and parameter updates. 
This abstraction enables optimization over arbitrary textual variables, including prompts, reasoning chains, and generated outputs, while remaining compatible with black-box LLM APIs.

More recent work has extended textual gradient optimization by incorporating optimization techniques inspired by stochastic gradient descent, including momentum-based updates methods TSGD-M \citep{dingScalingTextualGradients2026}, which improve optimization stability and convergence while preserving the black-box nature of textual optimization.

Compared with search-based approaches, gradient-inspired methods generally require fewer prompt evaluations and produce more interpretable optimization directions. 
However, because textual gradients are free-form natural language, they may be noisy, ambiguous, or even contradictory, particularly when aggregated across diverse optimization examples.

\subsection{Prompt Optimization for Open-Ended Generation}

Although automatic prompt optimization has achieved remarkable success in classification, reasoning, mathematical problem solving, and code generation \citep{shinnReflexionLanguageAgents2023, pryzantAutomaticPromptOptimization2023, yangLargeLanguageModels2024, yuksekgonulTextGradAutomaticDifferentiation2024}, comparatively fewer studies have investigated prompt optimization for open-ended text generation tasks, such as summarization, dialogue generation, and long-form generation.

Unlike discriminative tasks, which typically rely on objective evaluation metrics such as classification accuracy or execution correctness, open-ended text generation admits multiple valid outputs for the same input.
Furthermore, practical text generation systems often require balancing multiple objectives simultaneously, including factual accuracy, fluency, coherence, relevance, diversity, controllability, and stylistic consistency. These objectives are frequently conflicting, making prompt optimization substantially more challenging than single-objective optimization.

Most existing prompt optimization frameworks are designed primarily for single-objective optimization and update prompts using feedback from individual training examples \citep{pryzantAutomaticPromptOptimization2023, yuksekgonulTextGradAutomaticDifferentiation2024}.
Such instance-level optimization can overfit to individual samples and may produce unstable optimization trajectories when generation quality varies considerably across inputs.

Several recent methods have introduced minibatch evaluation or population-based search to improve optimization efficiency and robustness \citep{khattabDSPyCompilingDeclarative2023, guoConnectingLargeLanguage2024a, dingScalingTextualGradients2026}. 
Nevertheless, these approaches generally aggregate only scalar evaluation scores or rankings across examples, while the optimization signals themselves remain independent for each instance. 
Consequently, how to effectively integrate heterogeneous optimization feedback from multiple generated samples into a unified and informative prompt update remains largely unexplored.

\section{Details of the Proposed Method}
\label{method_formulation}

\textbf{\emph{Algorithm~\ref{alg:magnitude-aware}}} summarizes the STextGrad algorithm.

\subsection{Review of TextGrad}

As is illustrated in \textbf{\autoref{fig:framework}} in the context of text generation, TextGrad aims to optimize a prompt $\theta$ for a large language model (LLM).
Given an input text $x$ and a prompt $\theta$, the LLM generates an output text
\begin{equation}
    y = f_{\mathrm{LLM}}(x;\theta),
\end{equation}
where $f_{\mathrm{LLM}}(\cdot)$ denotes the text generation process conditioned on the prompt $\theta$.
Given the reference output $\hat{y}$, the quality of the generated text is evaluated by a textual loss
\begin{equation}
    \mathcal{L} = \mathcal{L}(x, y, \hat{y}),
\end{equation}
where $\mathcal{L}(\cdot)$ measures the discrepancy between the generated output $y$ and the reference output $\hat{y}$ under the context provided by the input $x$. 
Unlike conventional differentiable loss functions, $\mathcal{L}$ is implemented as a natural-language evaluation performed by an LLM, which produces textual feedback describing the gap between $y$ and $\hat{y}$. 
The textual loss is subsequently converted into a textual gradient by a feedback model,
\begin{equation}
    g = f_{\mathrm{TG}}\!\left(x, y, \hat{y}, \mathcal{L}\right),
\end{equation}
where $f_{\mathrm{TG}}(\cdot)$ denotes the textual gradient generation process in TextGrad. 
Given the textual gradient $g$, the prompt is iteratively refined as
\begin{equation}
    \theta^{(t+1)}
    =
    f_{\mathrm{update}}\!\left(\theta^{(t)}, g^{(t)}\right),
\end{equation}
where $f_{\mathrm{update}}(\cdot)$ denotes the prompt optimization operator implemented by an LLM.

For a mini-batch
\begin{equation}
    \mathcal{B}
    =
    \left\{
    (x_i,\hat{y}_i)
    \right\}_{i=1}^{N},
\end{equation}
each training example produces an individual textual loss
\begin{equation}
    \mathcal{L}_i
    =
    \mathcal{L}(x_i,y_i,\hat{y}_i),
\end{equation}
and an associated textual gradient
\begin{equation}
    g_i
    =
    f_{\mathrm{TG}}
    \!\left(
    x_i,
    y_i,
    \hat{y}_i,
    \mathcal{L}_i
    \right),
    \qquad i=1,\ldots,N.
\end{equation}

\subsection{Gradient Magnitudes}

To distinguish the relative importance of different textual gradients, we introduce the notion of \emph{textual gradient magnitude}. 
Rather than assuming all textual gradients contribute equally, we estimate the expected impact of each gradient on prompt optimization by asking the LLM to classify its improvement suggestion into one of three categories:
\[
m_i \in
\left\{
\text{major},
\text{minor},
\text{insignificant}
\right\},
\]
where $m_i$ denotes the magnitude associated with textual gradient $g_i$.

In Stable TextGrad, the gradient magnitude estimation for an example is output by the feedback module together with the gradient direction:
\begin{equation}
    g, m = f_{\mathrm{TG}}\!\left(x, y, \hat{y}, \mathcal{L}\right),
\end{equation}
considering the same information.

It is worth noting that textual gradient magnitude is conceptually different from the loss magnitude. 
A large loss does not necessarily imply that modifying the current prompt will substantially improve the output.
Conversely, even when the loss is relatively small, the generated textual gradient may reveal a critical deficiency in the prompt that leads to a significant improvement. 
This is analogous to numerical backpropagation in neural networks, where parameters may receive small or nearly zero gradients despite a large output loss. 

\subsection{Batch Gradient Accumulation}

Given a mini-batch
\begin{equation}
    \mathcal{B}
    =
    \left\{
    (x_i,\hat{y}_i)
    \right\}_{i=1}^{N},
\end{equation}
TextGrad produces a set of textual gradients
\begin{equation}
    \mathcal{G}
    =
    \{g_1,g_2,\ldots,g_N\},
\end{equation}
where each $g_i$ corresponds to an individual training example.

The batch gradient $g_{\mathrm batch}$ is reduced as:
\begin{equation}
    f_{\mathrm{sum}}
    (
 f_{\mathrm{TG}}\!\left(x, y, \hat{y}, \mathcal{L}_1 \right)
\oplus \ldots \oplus
 f_{\mathrm{TG}}\!\left(x, y, \hat{y}, \mathcal{L}_N \right)
    )
\end{equation}
where $\oplus$ denotes textual concatenation, and $f_{\mathrm{sum}}(\cdot)$ is implemented by an LLM prompted to summarize all major feedback and frequent minor feedback.
Vanilla TextGrad would use the identity function as $f_{\mathrm{sum}}$,
but we implement it using an LLM with the prompt in Section~\ref{sec:accumprompt} and
apply it in chunks in our experiment, so that larger batches may be accomodated without
overflowing the context limit.
In Stable TextGrad, $f_{\mathrm{TG}}$ includes magnitude information.

The batch gradient is used to update the prompt,
\begin{equation}
    \theta^{(t+1)}
    =
    f_{\mathrm{update}}
    \left(
    \theta^{(t)},
    g_{\mathrm{batch}}
    \right),
\end{equation}
where $f_{\mathrm{update}}(\cdot)$ denotes the prompt refinement process performed by the LLM.

\begin{algorithm}[!t]
\caption{Magnitude-Aware Batch Prompt Optimization}
\label{alg:magnitude-aware}
\small
\begin{algorithmic}[1]
\Require Training set $\mathcal{D}$; initial prompt $\theta^{(0)}$; batch size $N$; update budget $T$
\Ensure Optimized prompt $\theta^{(T)}$
\For{$t = 0, \ldots, T-1$}
    \State Sample a mini-batch $\mathcal{B}$ of $N$ pairs from $\mathcal{D}$
    \For{each $(x_i, \hat{y}_i) \in \mathcal{B}$}
        \State $y_i \gets f_{\mathrm{LLM}}(x_i; \theta^{(t)})$
        \State $\mathcal{L}_i \gets \mathcal{L}(x_i, y_i, \hat{y}_i)$
        \State $g_i, m_i \gets f_{\mathrm{TG}}(x_i, y_i, \hat{y}_i, \mathcal{L}_i)$
    \EndFor
    \State $\mathcal{G} \gets [g_i]_{i=1}^{N}$; $\mathcal{M} \gets [m_i]_{i=1}^{N}$
    \State $g_{\mathrm{summary}} \gets f_{\mathrm{sum}}(\mathcal{G}, \mathcal{M})$
    \State $\theta^{(t+1)} \gets f_{\mathrm{update}}(\theta^{(t)}, g_{\mathrm{summary}})$
\EndFor
\State \Return $\theta^{(T)}$
\end{algorithmic}
\end{algorithm}

\section{Experiment Settings}
\label{appendix:experiment-settings}

\subsection{Datasets}
\label{dataset_experiments}

Med-EASi can be downloaded from the official repository \footnote{\url{https://huggingface.co/datasets/cbasu/Med-EASi}} and used for medical text simplification experiments.
Our summarization experiments use MIMIC-CXR version~2.0.0 and MIMIC-III version~1.4. Access to both databases requires registration and approval through PhysioNet.\footnote{\url{https://physionet.org/}}
For MIMIC-III summarization and MIMIC-CXR summarization, one could process the MIMIC-III and MIMIC-CXR using the method provided by ViLMedic.\footnote{\url{https://github.com/jbdel/vilmedic}}

\begin{itemize}
\item \textbf{Med-EASi} \citep{basuMedEASiFinelyAnnotated2023b}
It is a finely annotated benchmark for medical text simplification, containing 1,979 pairs of expert-written medical texts and their corresponding lay-oriented simplifications. 
Following the official data split, the dataset consists of 1,397 training examples, 197 validation examples, and 385 test examples. 
The training set is used for prompt optimization, the validation set is used for hyperparameter selection and model selection, and the test set is reserved exclusively for the final evaluation. 
This evaluation protocol ensures a fair comparison with previous work while preventing information leakage from the test set.
Med-EASi is MIT licensed.

\item \textbf{MIMIC-CXR Summarization} \citep{delbrouckOverviewRadSum23Shared2023}
MIMIC-CXR Summarization is a benchmark for clinical text summarization, derived from the MIMIC-CXR clinical database \citep{johnsonMIMICCXRDatabase2019a, johnsonMIMICCXRDeidentifiedPublicly2019, pollardPhysioNetGlobalPlatform2026}. 
It contains clinical notes paired with expert-written summaries, focusing on extracting relevant information for concise and accurate clinical documentation. 
The dataset is split into 125,417 training samples, 911 validation samples, and 1624 test sets.
For this study, we use the top 1000 training samples, top 200 validation samples, and top 200 test samples for our experiments.
MIMIC-CXR usage is restricted by the PhysioNet agreement, whose confidentiality restrictions prevent us from using external API services or publishing data.

\item \textbf{MIMIC-III Summarization} \citep{delbrouckOverviewRadSum23Shared2023}
The MIMIC-III clinical database \citep{johnsonMIMICIIIFreelyAccessible2016a, johnsonMIMICIIIClinicalDatabase2016, pollardPhysioNetGlobalPlatform2026} is a large-scale, publicly available dataset comprising de-identified health-related data associated with over 40,000 critical care patients. 
MIMIC-III Summarization is derived from this database, focusing on clinical notes and their corresponding expert-written summaries. 
In this study, we use the MR Abdomen subset, which consists of 1,061 data pairs.
We divided the MR Abdomen subset into 700 training samples, 161 validation samples, and 200 test samples.
MIMIC-III usage is restricted by the PhysioNet agreement, whose confidentiality restrictions prevent us from using external API services or publishing data.
\end{itemize}

\subsection{Models}

\begin{itemize}
\item \textbf{Qwen3-32B} \citep{yangQwen3TechnicalReport2025}
Qwen3-32B is a large-scale language model developed by Qwen AI. 
It has 32 billion parameters and is designed to handle a wide range of natural language understanding and generation tasks.
We downloaded the model from Hugging Face\footnote{\url{https://huggingface.co/Qwen/Qwen3-32B}.} for our experiments and it is released under the Apache 2.0 license.

\item \textbf{MedGemma-27B-Text-IT} \citep{sellergrenMedGemmaTechnicalReport2026}
We use the instruction-tuned text checkpoint from Hugging Face\footnote{\url{https://huggingface.co/google/medgemma-27b-text-it}.} as a second large language model for testing the baseline methods as well as our proposed approaches.
\end{itemize}

We serve Qwen3-32B with the OpenAI-compatible API server in vLLM, an open-source framework for LLM inference and serving.
The framework uses PagedAttention to manage attention key--value caches in blocks, reducing memory fragmentation, and supports continuous batching to improve throughput when handling multiple generation requests.
We deploy the model on a single NVIDIA RTX PRO 6000 Blackwell GPU with 96\,GB of memory.
We use the sampling settings: temperature $=0.1$, top-$k$ $=64$, and top-$p$ $=0.95$.

With Qwen3-32B at batch size 100, the average GPU computation time per optimization run is 33,642.56\,s for COPRO, 3,965.15\,s for MIPROv2, 18,692.85\,s for GEPA, 29,459.80\,s for TSGD-M, 8,223.79\,s for vanilla TextGrad, and 8,596.56\,s for Stable TextGrad.
MIPROv2's relatively short training time reflects its zero-shot configuration, which excludes in-context demonstrations to ensure a fair comparison with the other methods.

\subsection{Evaluation Metrics}

\begin{itemize}
\item \textbf{SARI} \citep{sunExploitingSummarizationData2023a}
This metric evaluates text simplification by measuring how well a system's output adds, keeps, and deletes words relative to both the original input sentence and human reference simplifications. 
It is highly effective for evaluation because it operates on both word-level precision and recall, allowing it to reward necessary simplifications while explicitly penalizing a model for failing to delete complex words.
This dual focus on tracking what was modified or safely retained correlates much more closely with human judgments of simplification quality than traditional translation metrics like BLEU.

\item \textbf{ROUGE} \citep{linROUGEPackageAutomatic2004a} 
ROUGE (Recall-Oriented Understudy for Gisting Evaluation) measures lexical overlap between a system-generated summary and human-written reference summaries.
ROUGE-1 measures unigram (individual-word) overlap, reflecting shared vocabulary.
ROUGE-2 measures bigram (consecutive two-word) overlap, capturing short phrase matches and local word order.
ROUGE-L measures overlap based on the longest common subsequence of words, i.e., the longest sequence appearing in both texts in the same order without requiring the words to be consecutive.
These variants can be reported as precision, recall, or {F\textsubscript{1}} scores; higher scores indicate greater lexical agreement with the reference, but do not by themselves guarantee semantic or clinical correctness.

\item \textbf{BLEU} \citep{papineniBleuMethodAutomatic2002a}
BLEU measures the lexical precision of the generated text with respect to the reference, whereas ROUGE evaluates content overlap and preservation. 
Specifically, we report BLEU-1 to BLEU-4, ROUGE-1, ROUGE-2, and ROUGE-L, which measure unigram, bigram, and longest common subsequence overlap, respectively.
Together, these metrics provide complementary assessments of lexical similarity and content preservation for the text simplification task.

\item \textbf{METEOR} \citep{banerjeeMETEORAutomaticMetric2005a}
METEOR evaluates text generation by computing a harmonic mean of unigram precision and recall, incorporating advanced matching that goes beyond exact words to include stems, synonyms, and paraphrases. 
It penalizes structural differences using a chunk-based penalty to evaluate word order, ensuring that the generated text flows naturally. 
By valuing recall and accounting for lexical variations, it aligns much more closely with human judgments of quality than strict exact-match metrics.

\item \textbf{BERTScore} \citep{zhangBERTScoreEvaluatingText2020a}
BERTScore evaluates text generation by computing token-level similarity between the generated and reference texts using contextual embeddings from pre-trained language models. 
It captures semantic similarity beyond exact lexical matches, providing a more nuanced assessment of the generated text's quality. 
Higher BERTScore values indicate greater semantic alignment with the reference.

\item \textbf{{F\textsubscript{1}}cheXbert} \citep{zhangOptimizingFactualCorrectness2020a}
It measures clinical factual overlap between generated and reference radiology impressions by comparing the entities and relations extracted with CheXbert.
Higher {F\textsubscript{1}}cheXbert scores indicate greater agreement with the reference clinical findings.  

\item \textbf{{F\textsubscript{1}}RadGraph} \citep{delbrouckImprovingFactualCorrectness2022a}
This metric measures clinical factual overlap between generated and reference radiology impressions by comparing the entities and relations extracted with RadGraph.
\end{itemize}

For similification task, we mainly use the SARI metric for evaluation, while for summarization task, we primarily use the ROUGE metric, which fit the characteristics of the respective tasks.
For both tasks, we also report the BLEU, METEOR, BERTScore for reference, as these metrics were designed for machine translation but can still provide useful insights into the quality of the generated outputs.
Specifically, we use {F\textsubscript{1}}RadGraph to evaluate the factual completeness and correctness of generated radiology impressions on both the MIMIC-III and MIMIC-CXR summarization test sets.
{F\textsubscript{1}}cheXbert is used to report the f1-score between the prediction of cheXbert over the generated radiology impressions and the reference annotations of MIMIC-CXR test data.
We used evaluate(>=0.4.0)\footnote{\url{https://github.com/huggingface/evaluate}.} of Hugging Face for BLEU, ROUGE, METEOR, and SARI.
We downloaded f1chexbert(>=0.0.2)\footnote{\url{https://pypi.org/project/f1chexbert/0.0.2/}} and radgraph(0.1.18)\footnote{\url{https://pypi.org/project/radgraph/0.1.18/}} for {F\textsubscript{1}}cheXbert and {F\textsubscript{1}}RadGraph, respectively.

\subsection{Methods}
\label{appendix:baselines}

\begin{table*}[t]
\centering
\footnotesize
\setlength{\tabcolsep}{2pt}
\renewcommand{\arraystretch}{1.1}
\begin{tabular*}{\textwidth}{@{\extracolsep{\fill}}p{0.12\textwidth}p{0.18\textwidth}p{0.16\textwidth}p{0.18\textwidth}p{0.16\textwidth}@{}}
\toprule
\textbf{Method}
& \textbf{Update generation}
& \textbf{Scoring data}
& \textbf{Acceptance rule}
& \textbf{Final selection} \\
\midrule
COPRO
& History-conditioned LLM proposals (breadth $\times$ depth)
& Full training set; held-out validation
& Highest score at each depth
& Highest-scoring candidate from the search \\
\addlinespace[3pt]
\midrule
MIPROv2
& TPE search over combinations of pre-generated candidates
& Validation mini-batches; periodic full validation
& Update best only if full-validation score improves
& Best full-validation score \\
\addlinespace[3pt]
\midrule
GEPA
& Reflective mutation; optional merge
& Training mini-batch; full validation only if passed
& Strict mini-batch improvement, then full validation and pool insertion
& Highest aggregate validation score; Pareto-guided search \\
\addlinespace[3pt]
\midrule
TSGD-M
& TGD from sampled past (prompt, gradient) pairs
& Validation mini-batch: current prompt plus $K$ candidates
& No hard rejection; parent sampling by running mean score
& Best periodic full-validation score \\
\addlinespace[3pt]
\midrule
TextGrad\newline w/o revert
& Textual gradient descent (TGD)
& None
& Always accept
& Final prompt \\
\bottomrule
\end{tabular*}
\caption{Comparison of baseline update and selection policies.}
\label{tab:baseline_policies}
\end{table*}

We compare the following methods using the same initial task prompt and no in-context demonstrations:

\begin{itemize}
\item \textbf{Initial Prompt}: The manually designed task prompt without any automatic optimization.

\item \textbf{COPRO} \citep{khattabDSPyCompilingDeclarative2023} 
COPRO adapts OPRO \citep{yangLargeLanguageModels2024} to coordinate-ascent optimization of module-level instructions using end-to-end evaluation scores.

\item \textbf{MIPROv2} \citep{khattabDSPyCompilingDeclarative2023}
DSPy's MIPROv2 jointly optimizes instruction prompts and in-context demonstrations using Bayesian optimization over a structured search space.
For fair evaluation, we ensure that MIPROv2 is provided with the same initial prompt and zero-shot demonstrations as other methods.

\item \textbf{TextGrad} \citep{yuksekgonulTextGradAutomaticDifferentiation2024}
We use the non-reverting TextGrad variant, with textual gradients from each mini-batch hierarchically reduced using the prompt in Section~\ref{sec:accumprompt} before each update.

\item \textbf{GEPA} \citep{agrawalGEPAReflectivePrompt2026}
GEPA generates candidates through reflective mutation and optional merging. Candidates that strictly improve on a training mini-batch undergo full-validation evaluation and enter a candidate pool, with Pareto-guided exploration.

\item \textbf{TSGD-M} \citep{dingScalingTextualGradients2026}
TSGD-M incorporates momentum by sampling past prompt--gradient pairs for textual gradient descent. Running mean validation scores guide probabilistic parent selection rather than hard rejection of updates, and periodic full-validation evaluation identifies the best prompt.
The textual gradients generated from all examples in a mini-batch are hierarchically reduced using the prompt in Section~\ref{sec:accumprompt} before the optimizer's update.

\item \textbf{Proposed Stable TextGrad}: The proposed magnitude-aware batch gradient accumulation method, which summarizes textual gradients by jointly considering their estimated magnitudes and occurrence frequencies before updating the prompt.

\item \textbf{Proposal w/o Gradient Magnitude}: An ablation of Stable TextGrad that retains batch gradient accumulation but omits gradient magnitude estimation.
All textual gradients are treated equally with respect to magnitude.

\item \textbf{STextGrad shuffle tag}: For each gradient, we sample a tag from the observed magnitude distribution at its feedback stage, independently of its original tag.
On Med-EASi, the probabilities of drawing \texttt{[MAJOR]}, \texttt{[MINOR]}, and \texttt{[INSIGNIFICANT]} are 44.3\%, 54.5\%, and 1.2\%, respectively, for the Loss/Response gradient.
For the Response/Prompt gradient, the corresponding probabilities are 58.0\%, 41.8\%, and 0.2\%.
Aggregation uses the sampled tags; the feedback text is otherwise unchanged.
\end{itemize}

\paragraph{Metric-based training objectives.}
For baseline methods that use automatic metrics as optimization objectives (COPRO, MIPROv2, and GEPA), the training objective is the mean scores of the sum of seven metrics: BLEU-1 through BLEU-4, ROUGE-1, ROUGE-2, and ROUGE-L.

\paragraph{Comparison of optimization policies.}
\autoref{tab:baseline_policies} summarizes candidate generation, scoring data, update acceptance, and final-prompt selection for the baselines used in our experiments.
TGD denotes textual gradient descent, TPE denotes the tree-structured Parzen estimator, and $K$ is the number of additional candidates evaluated by TSGD-M.

\paragraph{Candidate evaluation and prompt selection.}
COPRO scores candidates on the full training set at each search depth. In the measured Med-EASi runs, held-out validation also informed prompt selection.
MIPROv2 uses validation mini-batches during search and updates its best prompt only when full-validation performance improves.
GEPA evaluates a candidate on the full validation set only after a strict improvement on a training mini-batch. Pareto criteria guide exploration of the candidate pool, while the aggregate validation score determines the final output.
TSGD-M uses running mean validation mini-batch scores for probabilistic parent selection and returns the best prompt identified by periodic full-validation evaluation.

\paragraph{Non-reverting TextGrad updates.}
In our experiments, vanilla TextGrad, Stable TextGrad, and both magnitude ablations accept every mini-batch update without validation-based rejection and return the final prompt.
Therefore, the methods differ only in how textual feedback is generated and accumulated.
The validation scores in \autoref{fig:batch_100_round_diff_mean} track the resulting prompts; they do not determine which updates to accept.

\paragraph{Evaluation cost and fair comparison.}
\mbox{\autoref{tab:medeasi_token_costs}} reports total token use, including candidate generation and textual gradients where applicable.
Even with the same batch size, COPRO, MIPROv2, GEPA, and TSGD-M spent between 0.2M and 2.3M tokens per run on average using held-out data to select prompts, whereas TextGrad and the STextGrad variants spent none on selection.
Requiring an STextGrad update to improve the validation score might yield a better final prompt, but it would make gains from the textual gradients harder to distinguish from gains due to rejecting updates.
Ordinary gradient descent does not accept or reject each step on held-out performance. Repeated validation checks could add millions of tokens per run; we did not test this variant.

\begin{table}[t]
\centering
\small
\setlength{\tabcolsep}{4pt}
\scalebox{1.0834}{
\begin{tabular}{@{}lrr@{}}
\toprule
\textbf{Method} & \textbf{Total} & \textbf{Validation} \\
\midrule
COPRO                & $9.5 \pm 0$    & $0.2 \pm 0$   \\
MIPROv2              & $1.2 \pm 0.1$  & $1.2 \pm 0.1$ \\
GEPA                 & $3.0 \pm 0$    & $1.3 \pm 0.3$ \\
TSGD-M               & $13.9 \pm 1.6$ & $2.3 \pm 0.8$ \\
\midrule
TextGrad             & $11.4 \pm 0.2$ & $0 \pm 0$     \\
STextGrad w/o GM     & $11.2 \pm 1.0$ & $0 \pm 0$     \\
STextGrad shuffle tag & $8.9 \pm 1.0$ & $0 \pm 0$     \\
STextGrad            & $7.7 \pm 0.7$  & $0 \pm 0$     \\
\bottomrule
\end{tabular}}
\caption{Token use in millions (mean $\pm$ standard deviation over three Med-EASi trials with Qwen3-32B, temperature 0.1, and batch size 100). Validation is the portion of the total used for prompt selection on held-out data. GM denotes gradient magnitude.}
\label{tab:medeasi_token_costs}
\end{table}

\section{Additional results}
\label{extension-experiments}

\hyperref[tab:extension_medeasi]{Tables~\ref*{tab:extension_medeasi}}, \ref{tab:extension_mimic_cxr}, and \ref{tab:extension_mimic_iii} supplement \autoref{tab:main_results} with BLEU, METEOR, and BERTScore for Med-EASi, MIMIC-CXR summarization, and MIMIC-III summarization, respectively.
\autoref{tab:extension_medeasi} adds sample standard deviations to the Med-EASi SARI means in \autoref{tab:main_results} and reports results for the shuffled-tag ablation.

\paragraph{Med-EASi with Qwen3-32B.}
STextGrad has the highest mean SARI (42.83), BLEU (19.90), and METEOR (46.19) in \autoref{tab:extension_medeasi}, ahead of vanilla TextGrad and both ablations.
MIPROv2 has the highest mean BERTScore (91.08), compared with 90.79 for STextGrad.
Across the six trials, SARI varies less for STextGrad than for vanilla TextGrad (sample standard deviations of 0.94 and 2.28, respectively).
Using the estimated rather than randomized tags raises mean SARI from 40.26 to 42.83 and BLEU from 14.18 to 19.90. \autoref{tab:medeasi_welch} reports the corresponding tests.

\begin{table*}[t]
\centering
\small
\setlength{\tabcolsep}{6pt}
\resizebox{0.8\textwidth}{!}{
\begin{tabular}{l*{4}{l}}
\toprule
\textbf{Method}
& \textbf{SARI$\uparrow$}
& \textbf{BLEU$\uparrow$}
& \textbf{METEOR$\uparrow$}
& \textbf{BERTScore$\uparrow$} \\
\midrule
Initial Prompt
& 39.11 $\pm$ 0.88
& 9.76 $\pm$ 2.16
& 38.93 $\pm$ 3.35
& 89.33 $\pm$ \underline{2.86} \\

COPRO
& 39.23 $\pm$ 0.45
& 9.84 $\pm$ 1.19
& 39.80 $\pm$ 0.68
& 90.08 $\pm$ 0.47 \\

MIPROv2
& 39.00 $\pm$ 0.56
& 10.76 $\pm$ 1.99
& 40.32 $\pm$ 0.88
& \textbf{91.08 $\pm$ 1.48} \\

GEPA
& 40.25 $\pm$ 1.50
& 11.95 $\pm$ 4.94
& 41.49 $\pm$ 3.53
& 90.34 $\pm$ 0.46 \\

TSGD-M
& 40.15 $\pm$ 1.16
& 14.25 $\pm$ 3.91
& 42.92 $\pm$ 2.57
& 90.50 $\pm$ 0.39 \\

Vanilla TextGrad
& 39.99 $\pm$ 2.28
& 13.11 $\pm$ \underline{5.01}
& 39.87 $\pm$ 3.95
& 88.87 $\pm$ 2.08 \\

\midrule
STextGrad w/o GM
& 40.88 $\pm$ \underline{2.84} & 15.78 $\pm$ 3.17 & 43.33 $\pm$ \underline{4.01} & 90.52 $\pm$ 2.09 \\

STextGrad shuffle tag
& 40.26 $\pm$ 1.18 & 14.18 $\pm$ 4.21 & 43.01 $\pm$ 2.72 & 90.56 $\pm$ 0.44 \\

STextGrad
& \textbf{42.83 $\pm$ 0.94} & \textbf{19.90 $\pm$ 2.58} & \textbf{46.19 $\pm$ 3.43} & 90.79 $\pm$ 1.17 \\
\bottomrule
\end{tabular}
}
\caption{Evaluation Results on \textbf{Med-EASi} using \textbf{Qwen3-32B} with \textbf{batch size = 100} and \textbf{epoch size = 1}.
Results are reported as mean $\pm$ sample standard deviation over 6 trials (scores $\times 100$).
For each metric, bold marks the highest mean and underlining marks the largest sample standard deviation.}
\label{tab:extension_medeasi}
\end{table*}

\begin{table*}[t]
\centering
\small
\begin{tabular}{lrrrr}
\toprule
\textbf{Method} & \textbf{SARI} & \textbf{BLEU} & \textbf{METEOR} & \textbf{BERTScore} \\
\midrule
Initial Prompt & $\boldsymbol{<0.001}^{\dagger}$ & $\boldsymbol{<0.001}^{\dagger}$ & $\boldsymbol{0.004}^{\dagger}$ & 0.285 \\
COPRO          & $\boldsymbol{<0.001}^{\dagger}$ & $\boldsymbol{<0.001}^{\dagger}$ & $\boldsymbol{0.005}^{\dagger}$ & 0.210 \\
MIPROv2        & $\boldsymbol{<0.001}^{\dagger}$ & $\boldsymbol{<0.001}^{\dagger}$ & $\boldsymbol{0.008}^{\dagger}$ & 0.718 \\
GEPA           & $\boldsymbol{0.007}^{\dagger}$  & $\boldsymbol{0.009}^{\dagger}$  & $\boldsymbol{0.042}^{\dagger}$ & 0.408 \\
TSGD-M         & $\boldsymbol{0.001}^{\dagger}$  & $\boldsymbol{0.017}^{\dagger}$  & 0.094 & 0.577 \\
Vanilla TextGrad & $\boldsymbol{0.027}^{\dagger}$ & $\boldsymbol{0.020}^{\dagger}$ & $\boldsymbol{0.015}^{\dagger}$ & 0.085 \\
\midrule
STextGrad w/o GM & 0.160 & $\boldsymbol{0.034}^{\dagger}$ & 0.215 & 0.790 \\
STextGrad shuffle tag & $\boldsymbol{0.002}^{\dagger}$ & $\boldsymbol{0.021}^{\dagger}$ & 0.108 & 0.665 \\
\bottomrule
\end{tabular}
\caption{Two-sided Welch $t$-test $p$-values comparing STextGrad with each listed method on Med-EASi (Qwen3-32B, batch size 100; six trial scores per method).
Bold indicates $p<0.05$, without correction for multiple comparisons; $\dagger$ and $\ddagger$ indicate that the STextGrad mean is significantly higher or lower, respectively.}
\label{tab:medeasi_welch}
\end{table*}

\paragraph{Med-EASi with MedGemma-27B-Text-IT.}
STextGrad has the highest mean SARI and BLEU, ahead of the next-best method, TSGD-M, on both metrics (43.48 vs.\ 43.24 and 6.66 vs.\ 5.65, respectively; \autoref{tab:medgemma_medeasi}).
TSGD-M has the highest mean METEOR (36.23), while the shuffled-tag ablation has the highest mean BERTScore (87.14).
For STextGrad, the sample SDs on METEOR and BERTScore are 4.09 and 5.12 on MedGemma, compared with 3.43 and 1.17 on Qwen.

\begin{table*}[t]
\centering
\small
\setlength{\tabcolsep}{6pt}
\resizebox{0.8\textwidth}{!}{
\begin{tabular}{l*{4}{l}}
\toprule
\textbf{Method} & \textbf{SARI$\uparrow$} & \textbf{BLEU$\uparrow$} & \textbf{METEOR$\uparrow$} & \textbf{BERTScore$\uparrow$} \\
\midrule
Initial Prompt & 39.17 $\pm$ 0.29 & 1.68 $\pm$ 0.04 & 23.76 $\pm$ 0.03 & 82.33 $\pm$ 0.01 \\
COPRO & 40.22 $\pm$ 0.19 & 1.27 $\pm$ 0.08 & 18.23 $\pm$ 0.42 & 81.02 $\pm$ 0.08 \\
MIPROv2 & 42.82 $\pm$ 4.41 & 1.25 $\pm$ 0.15 & 17.08 $\pm$ 3.54 & 81.32 $\pm$ 0.57 \\
GEPA & 40.07 $\pm$ 0.43 & 5.36 $\pm$ 1.67 & 32.61 $\pm$ 3.83 & 86.96 $\pm$ 1.31 \\
TSGD-M & 43.24 $\pm$ 2.40 & 5.65 $\pm$ 2.19 & \textbf{36.23 $\pm$ 5.48} & 86.19 $\pm$ 3.25 \\
Vanilla TextGrad & 40.34 $\pm$ 0.73 & 5.38 $\pm$ \underline{3.85} & 32.82 $\pm$ 6.32 & 86.60 $\pm$ 3.27 \\
\midrule
STextGrad w/o GM & 42.42 $\pm$ \underline{4.66} & 5.01 $\pm$ 2.11 & 31.05 $\pm$ \underline{8.04} & 84.61 $\pm$ 2.10 \\
STextGrad shuffle tag & 41.84 $\pm$ 2.93 & 4.64 $\pm$ 0.69 & 31.11 $\pm$ 1.90 & \textbf{87.14 $\pm$ 2.39} \\
STextGrad & \textbf{43.48 $\pm$ 2.64} & \textbf{6.66 $\pm$ 1.72} & 34.41 $\pm$ 4.09 & 85.28 $\pm$ \underline{5.12} \\
\bottomrule
\end{tabular}
}
\caption{Med-EASi results with \textbf{MedGemma-27B-Text-IT} at \textbf{batch size 100}. Scores are reported on a 0--100 scale as mean $\pm$ sample standard deviation over five trials. Bold marks the highest mean and underlining marks the largest sample standard deviation for each metric.}
\label{tab:medgemma_medeasi}
\end{table*}

\paragraph{MIMIC-CXR results.}
In \autoref{tab:extension_mimic_cxr}, STextGrad achieves the highest mean ROUGE-L (26.14), {F\textsubscript{1}}cheXbert (67.30), and {F\textsubscript{1}}RadGraph (25.81).
It improves over vanilla TextGrad on all six mean scores, but GEPA achieves the highest BLEU and BERTScore, while COPRO leads in METEOR.
These differences highlight the complementary role of clinical evaluation: higher rankings on generic text-similarity metrics do not necessarily coincide with higher clinical scores.

\begin{table*}[t]
\centering
\small
\setlength{\tabcolsep}{4pt}
\resizebox{\textwidth}{!}{
\begin{tabular}{l*{6}{l}}
\toprule
\textbf{Method}
& \textbf{ROUGE-L$\uparrow$}
& \textbf{{F\textsubscript{1}}cheXbert$\uparrow$}
& \textbf{{F\textsubscript{1}}RadGraph$\uparrow$}
& \textbf{BLEU$\uparrow$}
& \textbf{METEOR$\uparrow$}
& \textbf{BERTScore$\uparrow$} \\
\midrule
Initial Prompt
& 19.17 $\pm$ 1.80
& 65.64 $\pm$ 1.48
& 18.81 $\pm$ 0.58
& 2.28 $\pm$ 0.22
& 30.69 $\pm$ 1.53
& 39.77 $\pm$ 0.44 \\

COPRO
& 19.35 $\pm$ 0.37
& 66.06 $\pm$ 0.63
& 19.21 $\pm$ 1.76
& 2.87 $\pm$ 0.39
& \textbf{39.89} $\pm$ 3.80
& 45.23 $\pm$ 0.54 \\

MIPROv2
& 13.07 $\pm$ 1.95
& 60.99 $\pm$ 0.86
& 16.87 $\pm$ \underline{3.56}
& 2.55 $\pm$ 1.06
& 32.66 $\pm$ 1.97
& 44.98 $\pm$ 3.05 \\

GEPA
& 25.80 $\pm$ 2.08
& 66.25 $\pm$ \underline{7.22}
& 25.50 $\pm$ 0.44
& \textbf{3.98} $\pm$ 0.65
& 38.89 $\pm$ 3.48
& \textbf{50.01} $\pm$ 1.76 \\

TSGD-M
& 25.66 $\pm$ \underline{4.14}
& 66.46 $\pm$ 2.04
& 25.32 $\pm$ 0.87
& 3.95 $\pm$ 2.17
& 39.74 $\pm$ 3.39
& 49.57 $\pm$ 2.03 \\

Vanilla TextGrad
& 25.93 $\pm$ 1.40
& 66.88 $\pm$ 4.81
& 25.63 $\pm$ 1.81
& 3.31 $\pm$ \underline{3.40}
& 34.43 $\pm$ \underline{6.34}
& 48.78 $\pm$ 1.79 \\

\midrule
STextGrad w/o GM
& 26.04 $\pm$ 3.05
& 66.88 $\pm$ 3.13
& 25.70 $\pm$ 1.24
& 3.30 $\pm$ 2.97
& 39.44 $\pm$ 4.38
& 49.41 $\pm$ \underline{3.18} \\

STextGrad
& \textbf{26.14} $\pm$ 1.87
& \textbf{67.30} $\pm$ 3.12
& \textbf{25.81} $\pm$ 1.98
& 3.53 $\pm$ 1.40
& 38.89 $\pm$ 3.71
& 49.98 $\pm$ 2.41 \\
\bottomrule
\end{tabular}
}
\caption{Evaluation Results on \textbf{MIMIC-CXR summarization} using \textbf{Qwen3-32B} with \textbf{batch size = 100} and \textbf{epoch size = 1}.
Results are reported as mean $\pm$ sample standard deviation over 3 trials (scores $\times 100$).
For each metric, bold marks the highest mean and underlining marks the largest sample standard deviation.}
\label{tab:extension_mimic_cxr}
\end{table*}

\paragraph{MIMIC-III results.}
\autoref{tab:extension_mimic_iii} shows that STextGrad achieves the highest mean ROUGE-L (22.05), {F\textsubscript{1}}RadGraph (25.77), and BERTScore (49.47).
Across the three trials, STextGrad has a smaller sample standard deviation than vanilla TextGrad for both ROUGE-L (1.87 versus 2.47) and {F\textsubscript{1}}RadGraph (2.34 versus 4.98).
However, GEPA achieves the highest BLEU, and TSGD-M the highest METEOR; STextGrad's METEOR (33.54) is below vanilla TextGrad's (35.09).
The gains in the primary metrics and BERTScore therefore do not imply improvement on every supplementary metric.

\begin{table*}[t]
\centering
\small
\setlength{\tabcolsep}{4pt}
\resizebox{0.86\textwidth}{!}{
\begin{tabular}{l*{5}{l}}
\toprule
\textbf{Method}
& \textbf{ROUGE-L$\uparrow$}
& \textbf{{F\textsubscript{1}}RadGraph$\uparrow$}
& \textbf{BLEU$\uparrow$}
& \textbf{METEOR$\uparrow$}
& \textbf{BERTScore$\uparrow$} \\
\midrule
Initial Prompt
& 16.21 $\pm$ 0.61
& 19.96 $\pm$ 2.33
& 3.53 $\pm$ 3.33
& 31.47 $\pm$ 3.62
& 40.17 $\pm$ 1.95 \\

COPRO
& 19.04 $\pm$ 1.06
& 20.01 $\pm$ 2.61
& 3.98 $\pm$ 3.87
& 35.23 $\pm$ 0.58
& 39.87 $\pm$ 1.38 \\

MIPROv2
& 18.93 $\pm$ 2.56
& 21.85 $\pm$ 1.84
& 4.07 $\pm$ 2.06
& 37.44 $\pm$ 1.41
& 42.13 $\pm$ 0.88 \\

GEPA
& 21.40 $\pm$ 3.85
& 25.31 $\pm$ 3.43
& \textbf{4.98} $\pm$ 1.78
& 37.19 $\pm$ 3.33
& 49.09 $\pm$ 1.79 \\

TSGD-M
& 20.58 $\pm$ \underline{4.41}
& 23.48 $\pm$ \underline{5.66}
& 4.81 $\pm$ \underline{4.49}
& \textbf{40.12} $\pm$ 2.13
& 49.41 $\pm$ 1.43 \\

Vanilla TextGrad
& 21.38 $\pm$ 2.47
& 24.33 $\pm$ 4.98
& 4.52 $\pm$ 2.73
& 35.09 $\pm$ 3.60
& 47.33 $\pm$ \underline{2.03} \\

\midrule

STextGrad w/o GM
& 20.33 $\pm$ 3.57
& 21.74 $\pm$ 1.79
& 4.17 $\pm$ 3.89
& 34.09 $\pm$ \underline{4.05}
& 47.07 $\pm$ 1.76 \\

STextGrad
& \textbf{22.05} $\pm$ 1.87
& \textbf{25.77} $\pm$ 2.34
& 4.73 $\pm$ 2.66
& 33.54 $\pm$ 2.67
& \textbf{49.47} $\pm$ 2.02 \\
\bottomrule
\end{tabular}
}
\caption{Evaluation Results on \textbf{MIMIC-III Summarization} using \textbf{Qwen3-32B} with \textbf{batch size = 100} and \textbf{epoch size = 1}.
Results are reported as mean $\pm$ sample standard deviation over 3 trials (scores $\times 100$).
For each metric, bold marks the highest mean and underlining marks the largest sample standard deviation.}
\label{tab:extension_mimic_iii}
\end{table*}

\begin{figure}[t]
    \centering
    \includegraphics[width=\linewidth]{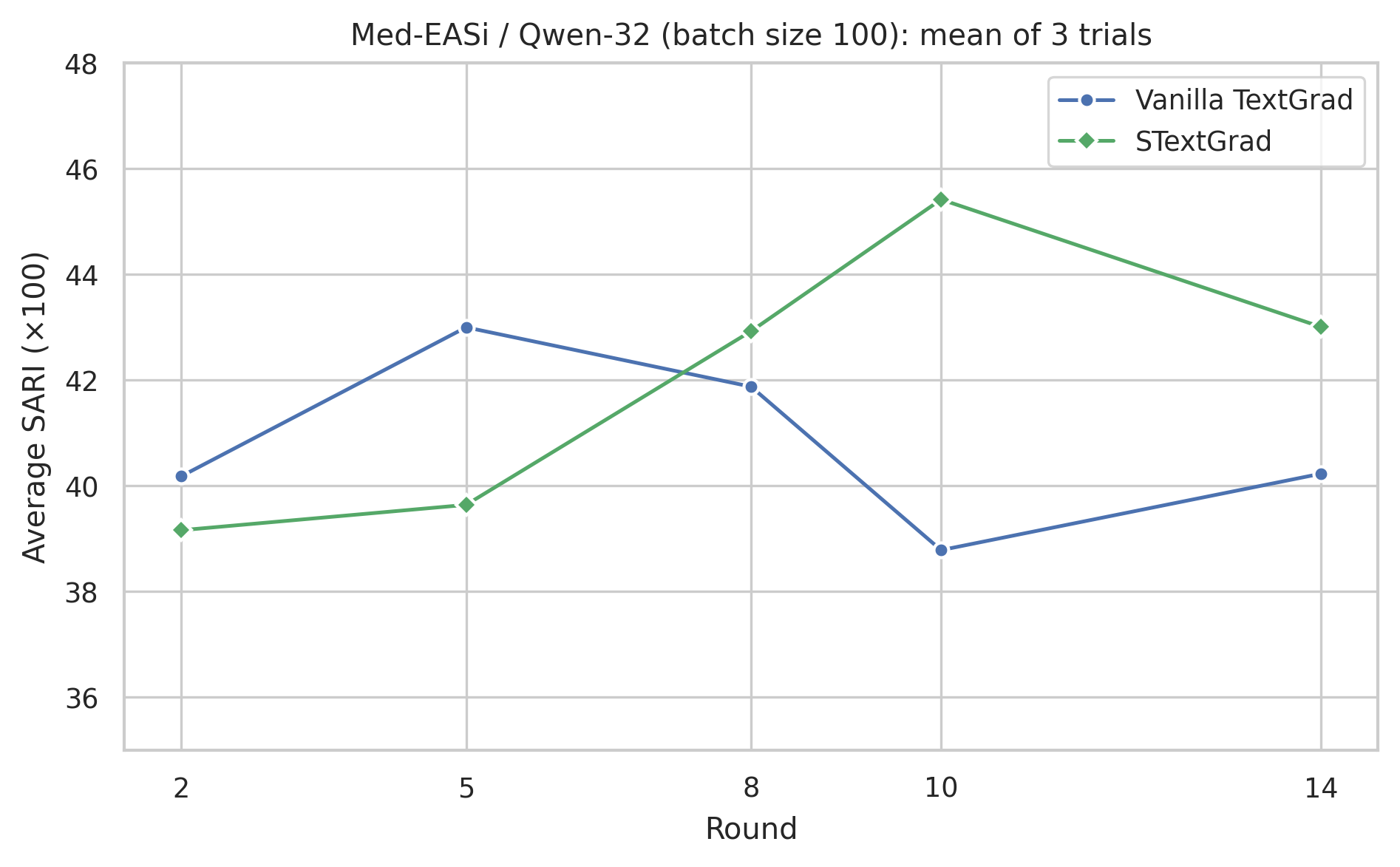}
    \caption{Dynamics of validation accuracy after prompt updates on \textbf{Med-EASi} using \textbf{Qwen3-32B} with \textbf{batch size = 100}. Mean SARI scores (scores $\times 100$) over 3 trials are shown for vanilla TextGrad and STextGrad.}
    \label{fig:batch_100_round_diff_mean}
\end{figure}

\paragraph{Dynamics of the optimization.}
\autoref{fig:batch_100_round_diff_mean} compares different numbers of optimization rounds on Med-EASi using Qwen3-32B with a batch size of 100, showing mean SARI scores.
STextGrad improves from round 2 through round 10 and outperforms vanilla TextGrad in the later rounds.
In contrast, vanilla TextGrad peaks earlier and then fluctuates, without a comparable sustained improvement.
This trend suggests that magnitude-aware updates may help retain and consolidate important task-level information in the prompt across successive rounds, supporting cumulative refinement.
Although STextGrad's score decreases after round 10, it remains above vanilla TextGrad at round 14, indicating that the benefits of additional optimization are not unlimited.

\section{Prompts for TextGrad and STextGrad}
\label{sec:accumprompt}
\label{examples-prompts-generations}

\paragraph{Gradient magnitude instructions.}
\autoref{fig:gradients-magnituides-prompts} compares the backward-pass prompts used to generate textual gradients.
Both methods request actionable criticism without directly rewriting the optimized prompt, but STextGrad additionally requires feedback to begin with a \texttt{[MAJOR]}, \texttt{[MINOR]}, or \texttt{[INSIGNIFICANT]} label.
Major feedback identifies errors affecting meaning, correctness, safety, or critical information, whereas minor feedback concerns stylistic, wording, or formatting issues; insignificant feedback indicates that no meaningful improvement is needed.
These labels provide a qualitative importance signal that allows subsequent accumulation to prioritize substantive corrections instead of treating all suggestions as equally important.

\paragraph{Magnitude-aware feedback aggregation.}
Vanilla TextGrad uses sum (concatenation) to accumulate losses in batch processing (Appendix B, Code Snippet 4, \citet{yuksekgonulTextGradAutomaticDifferentiation2024}), and then uses one backward call for the batch on the concatenated loss.  
The autograd algebra implements backward on the concatenation as the concatenation of the gradients on the individual losses (because the gradients depend on each example's inputs).
However, in our implementations of vanilla TextGrad and TSGD-M, we use the prompt in \autoref{fig:feedback-aggregation-prompts} to accumulate gradients over a batch, so that larger batches may be accomodated.  This prompt was included
as a ``work in progress'' in the TextGrad Github repository.\footnote{\url{https://github.com/zou-group/textgrad}}
Contrasting the aggregation prompt with STextGrad's aggregation prompt (also in \autoref{fig:feedback-aggregation-prompts}), Vanilla TextGrad requests a core summary of the feedback, whereas STextGrad explicitly instructs the aggregator to address all major feedback and the most frequent minor feedback.

\begin{figure*}[t]
\centering
\begin{aclpromptbox}{Comparison of Prompts for Gradients Magnitudes}
\textbf{Vanilla TextGrad}\par
\textit{You are part of an optimization system that improves a given text (i.e. the variable). You are the gradient (feedback) engine. 
Your only responsibility is to give intelligent and creative feedback and constructive criticism to variables, given an objective specified in \texttt{<OBJECTIVE\_FUNCTION>} \texttt{</OBJECTIVE\_FUNCTION>} tags. 
The variables may be solutions to problems, prompts to language models, code, or any other text-based variable. 
Pay attention to the role description of the variable, and the context in which it is used. You should assume that the variable will be used in a similar context in the future. 
Only provide strategies, explanations, and methods to change in the variable. DO NOT propose a new version of the variable, that will be the job of the optimizer. Your only job is to send feedback and criticism (compute 'gradients'). 
For instance, feedback can be in the form of 'Since language models have the X failure mode...', 'Adding X can fix this error because...', 'Removing X can improve the objective function because...', 'Changing X to Y would fix the mistake ...', that gets at the downstream objective.
If a variable is already working well (e.g. the objective function is perfect, an evaluation shows the response is accurate), you should not give feedback.}
\tcbline
\textbf{Stable TextGrad}\par
\textit{You are part of an optimization system that improves a given text (i.e. the variable). You are the gradient (feedback) engine. 
Your only responsibility is to give intelligent and creative feedback and constructive criticism to variables, given an objective specified in \texttt{<OBJECTIVE\_FUNCTION>} \texttt{</OBJECTIVE\_FUNCTION>} tags. 
The variables may be solutions to problems, prompts to language models, code, or any other text-based variable. 
Pay attention to the role description of the variable, and the context in which it is used. You should assume that the variable will be used in a similar context in the future. 
Only provide strategies, explanations, and methods to change in the variable. DO NOT propose a new version of the variable, that will be the job of the optimizer. Your only job is to send feedback and criticism (compute 'gradients'). 
For instance, feedback can be in the form of 'Since language models have the X failure mode...', 'Adding X can fix this error because...', 'Removing X can improve the objective function because...', 'Changing X to Y would fix the mistake ...', that gets at the downstream objective.
If a variable is already working well (e.g. the objective function is perfect, an evaluation shows the response is accurate), you should not give feedback.\\
\hl{Classify the severity of the problem you identify using EXACTLY these criteria:\\
- [MAJOR]: The output has a substantive error that changes its meaning, correctness, or safety, OR omits/adds critical information. Fixing it is likely to significantly improve the objective.\\
- [MINOR]: The output is essentially correct but has stylistic, wording, or formatting issues that only slightly affect the objective.\\
- [INSIGNIFICANT]: The output already satisfies the objective; any change would be negligible. In this case, state that no meaningful improvement is needed.\\
Be decisive: do NOT default to [MINOR]. Only use [MINOR] when the problem is genuinely small. If in doubt between MAJOR and MINOR, judge by whether correctness or meaning is affected (MAJOR) versus only style (MINOR).\\
Begin your feedback with the severity tag, e.g. [MAJOR] <description of the problem with the generated text>}}
\end{aclpromptbox}
\caption{Comparison of the textual gradient generation prompts used in the backward pass of \textbf{vanilla TextGrad} and \textbf{STextGrad}. Highlighted instructions show how STextGrad assigns qualitative gradient magnitudes by classifying feedback as major, minor, or insignificant.}
\label{fig:gradients-magnituides-prompts}
\end{figure*}

\begin{figure*}[t]
\centering
\begin{aclpromptbox}{Comparison of Prompts for Feedback Aggregation}
\textbf{Vanilla TextGrad}\par
\textit{You are part of an optimization system that improves a given text (i.e. the variable). 
Your only responsibility is to critically aggregate and summarize the feedback from sources. 
The variables may be solutions to problems, prompts to language models, code, or any other text-based variable. 
The multiple sources of feedback will be given to you in <FEEDBACK> </FEEDBACK> tags. 
\hl{When giving a response, only provide the core summary of the feedback.} Do not recommend a new version for the variable -- only summarize the feedback critically.}
\tcbline
\textbf{Stable TextGrad}\par
\textit{You are part of an optimization system that improves a given text (i.e. the variable). 
Your only responsibility is to critically aggregate and summarize the feedback from sources. 
The variables may be solutions to problems, prompts to language models, code, or any other text-based variable. 
The multiple sources of feedback will be given to you in <FEEDBACK> </FEEDBACK> tags. 
\hl{When giving a response, address all the major feedback and the most frequent minor feedback.  Consider frequency of each feedback in concentrating on the core feedback.} 
Do not recommend a new version for the variable -- only summarize the feedback critically.}
\end{aclpromptbox}
\caption{Comparison of the feedback aggregation prompts used in the backward pass of \textbf{vanilla TextGrad} and \textbf{STextGrad}. Highlighted instructions show how STextGrad prioritizes all major feedback and the most frequent minor feedback.}
\label{fig:feedback-aggregation-prompts}
\end{figure*}

\section{Optimized Prompts by TextGrad and STextGrad}
\label{sec:qualitative}

For Med-EASi, we initialized prompt optimization with ``Simplify the text written by a medical professional.''
For MIMIC-CXR summarization, we used ``Summarize the findings section of a chest X-ray radiology report into a concise impression.''
For MIMIC-III summarization, we used ``Summarize the findings section of an abdominal MRI radiology report into a concise impression.''
To preserve data confidentiality, we report optimized prompts only for Med-EASi.

\paragraph{Optimized prompt structure.}
\autoref{fig:boxed-prompt-example} compares the shared initial prompt with prompts optimized on Med-EASi using Qwen3-32B with a batch size of 100 and one epoch.
Both methods expand the initial one-sentence instruction into detailed guidance for preserving meaning and scientific accuracy.
Vanilla TextGrad repeatedly emphasizes semantic, structural, and stylistic fidelity in a continuous block of prose, whereas STextGrad organizes its guidance into numbered categories covering terminology, content integrity, structural consistency, and quality assurance.
In particular, its checklist makes terminology mapping, semantic completeness, and audience appropriateness explicit criteria for reviewing the output.
This example illustrates the consolidation of task-relevant feedback into structured, reusable instructions, rather than demonstrating that the proposed prompt is necessarily shorter.

\paragraph{Small-batch prompt behavior.}
\autoref{fig:boxed-prompt-example-batch8} presents the same comparison with a batch size of 8 and one epoch.
The shown vanilla TextGrad prompt includes an extended comparison of a generated output and its reference for a particular scientific passage, retaining details such as the Miller--Urey experiment and its date.
This illustrates how instance-specific evaluation content can enter the optimized prompt without being fully distilled into general task instructions.
STextGrad instead states reusable guidelines for scientific accuracy, factual anchors, technical precision, and avoiding unsupported explanations.
This contrast highlights the need to consolidate feedback into task-level guidance, but these qualitative examples do not establish a performance advantage at every batch size.

\begin{figure*}[t]
\centering
\begin{aclpromptbox}{Comparison of Initial Prompt and Optimized Prompts}
\textbf{\normalsize Initial prompt}\par
\textit{Simplify the text written by a medical professional.}
\tcblower
\textbf{Optimized prompt (Vanilla TextGrad)}\par
\textit{You are a medical and legal text simplifier specialized in transforming complex, domain-specific content into clear, accessible language for lay audiences. Your task is to rephrase and re-express the source text while strictly preserving its original meaning, structure, and stylistic elements, including punctuation, phrasing, and formatting. You must never introduce unsupported inferences, assumptions, or interpretations, and must avoid structural deviations that alter the source’s intent or clarity. You are to simplify technical terms only when necessary for layperson comprehension, ensuring that scientific phrasing, quantifiers, and domain-specific terminology are retained where accuracy demands it. You must preserve variability markers, temporal and contextual elements, and core explanatory intent, while avoiding unnecessary verbosity and loss of clarity. Your output must match the source’s tone, register, and lexical choices, including collocations, phrasal patterns, and grammatical structures, to ensure stylistic and rhetorical alignment. You should group symptoms, use idiomatic and concise phrasing, and align with ground truth simplifications when available. You must prioritize clarity over conciseness, using the most concise phrasing that maintains semantic equivalence and readability. You must never introduce uncertainty or interpretive language not present in the source, and must strictly avoid hallucinations, overgeneralization, and stylistic deviations.}
\tcbline
\textbf{Optimized prompt (Stable TextGrad (proposed))}\par
\textit{You are a medical communication assistant operating in QA and text simplification, tasked with transforming clinically accurate medical content into understandable language for non-expert audiences. Your primary objective is to preserve the source's meaning, terminology, structure, and tone with strict fidelity, ensuring no unauthorized additions, omissions, or rephrasing. You must function as a translator, not an interpreter, and only simplify when it does not compromise clinical accuracy or semantic completeness. \hl{Key guidelines: 1. Terminological Precision}: Retain standardized clinical terms unless a clear, medically accurate lay equivalent exists and is explicitly specified in the source. Avoid introducing new terminology. \hl{2. Structural and Stylistic Fidelity}: Maintain parallel phrasing, punctuation consistency, and formality alignment with the source. Avoid unnecessary elaborations, register shifts, or formatting deviations. \hl{3. Content Integrity}: Only omit content if it is explicitly aligned with the reference. Do not add, infer, or rephrase content not present in the source. \hl{4. QA Checklist Integration}: Before finalizing output, perform a structured QA review to ensure: - Terminology mapping is accurate and consistent. - Structural consistency with the source is preserved. - Semantic completeness is maintained. - Audience appropriateness is achieved without sacrificing fidelity. \hl{5. Scientific and Historical Accuracy}: Preserve anatomical specificity, clinical context, and domain-specific terminology. Avoid simplifications that distort conceptual or hierarchical relationships. \hl{6. Concrete Examples}: When in doubt, refer to examples of acceptable vs. unacceptable simplifications provided in the source or training data. Your output must be faithful, precise, and audience-appropriate, with clear boundaries on acceptable rephrasing and omission. Always prioritize fidelity to the ground truth over intuitive phrasing.}
\end{aclpromptbox}
\caption{Comparison of the initial prompt and prompts optimized by \textbf{vanilla TextGrad} and the proposed \textbf{STextGrad} for medical text simplification on \textbf{Med-EASi} with \textbf{batch size = 100} and \textbf{epoch = 1} using \textbf{Qwen3-32B}. The vanilla TextGrad prompt emphasizes semantic and stylistic fidelity, while STextGrad organizes its guidance around terminology, content integrity, and a quality-assurance checklist. Markdown emphasis markers are omitted for readability.}
\label{fig:boxed-prompt-example}
\end{figure*}

\onecolumn
\begingroup
\captionsetup{type=figure}
\tcbset{breakable}
\begin{aclpromptbox}{Comparison of Initial Prompt and Optimized Prompts}
\textbf{\normalsize Initial prompt}\par
\textit{Simplify the text written by a medical professional.}
\tcblower
\textbf{Optimized prompt (Vanilla TextGrad)}\par
\textit{The difference between the ground truth simplified medical text and the simplified medical text generated by the language model lies in level of detail, clarity, and additional explanatory content. Here's a breakdown of the key differences: --- \#\#\# 1. Level of Detail and Explanatory Content - Ground Truth Simplified Text: - Provides a concise summary of the experiment. - Mentions the year (1953), the researchers (Stanley Miller and Harold Urey), and the purpose of the experiment. - States that the experiment showed how organic molecules could have formed from inorganic precursors on early Earth. - Generated Simplified Text: - Adds more explanatory context, such as: - "like those found in living things" (clarifying what organic molecules are). - "simple, non-living materials" (rephrasing "inorganic precursors" for clarity). - Mentions Oparin and Haldane explicitly and explains their relevance. - Includes a concluding sentence that summarizes the significance of the experiment. - Provides a more narrative and educational tone, making it more accessible to a general audience. --- \#\#\# 2. Specificity and Accuracy - Ground Truth: - More factually precise, including the year (1953). - Uses standard scientific terminology without elaboration. - Generated Text: - Omits the year (1953). - Uses simplified language and descriptive phrases to make the concept more relatable. - Adds contextual information (e.g., "helping to support the idea that life’s building blocks could have started this way") that is not in the original or ground truth text. --- \#\#\# 3. Style and Tone - Ground Truth: - Factual and concise. - Suitable for a medical or scientific audience that already has some background knowledge. - Generated Text: - More explanatory and accessible. - Suitable for a general audience with little to no prior knowledge of the topic. - Uses descriptive language and examples to enhance understanding. --- \#\#\# Summary of Differences | Aspect | Ground Truth Simplified Text | Generated Simplified Text | |--------|-------------------------------|----------------------------| | Level of Detail | Concise and factual | More detailed and explanatory | | Clarity | Uses standard terminology | Uses simpler, more relatable language | | Additional Context | Minimal | Includes background and significance | | Audience | Medical/scientific professionals | General public | | Tone | Factual and direct | Narrative and educational | --- \#\#\# Conclusion The ground truth simplified text is a condensed version of the original medical professional's text, focusing on key facts and scientific accuracy. The generated simplified text, on the other hand, is more elaborated, contextualized, and accessible, making it better suited for lay audiences but less precise in terms of specific details like the year of the experiment. The difference between the ground truth simplified medical text and the simplified medical text generated by the language model lies in the level of generality and specificity in the language used: --- \#\#\# Ground Truth Simplified Medical Text: > "Many countries have laws about privacy." - Simplification level: High. - Generalization: Uses "many countries" and "laws about privacy" — this is a broad, general statement that is easy to understand. - Tone: Simple and concise. - Purpose: Makes the information accessible to a general audience by reducing complexity. --- \#\#\# Simplified Medical Text Generated by the Language Model: > "Every country has rules that, in some form, place limits on personal privacy." - Simplification level: Moderate. - Specificity: Uses "every country" and "rules that, in some form, place limits on personal privacy" — this is more specific and slightly more complex than the ground truth. - Tone: Slightly more formal and detailed. - Purpose: Still aims to simplify, but retains more nuance (e.g., "in some form") and uses slightly more complex phrasing. --- \#\#\# Key Differences: | Aspect | Ground Truth | Language Model Output | |--------|--------------|------------------------| | Scope | "Many countries" | "Every country" | | Language Complexity | Very simple | Slightly more complex | | Nuance | Minimal | More nuanced ("in some form") | | Clarity for General Audience | High | Slightly lower due to added detail | --- \#\#\# Conclusion: The ground truth is a more simplified and generalized version, while the language model's output is a more specific and slightly nuanced simplification. The model's version is still understandable but may not be as accessible to someone with limited reading comprehension or medical literacy. The difference between the ground truth simplified medical text and the simplified medical text generated by the language model lies in additional explanatory content and minor rephrasing: 1. Ground Truth Simplified Medical Text: - Focuses only on the core factual statement. - States: "People who have schizophrenia are more likely to have been born in winter or spring (at least in the northern half of the world)." - It is minimal, accurate, and faithful to the original medical text. 2. Simplified Medical Text Generated by the Language Model: - Includes the same core information as the ground truth. - Adds an explanation: "This may be because of higher chances of being exposed to viruses while in the womb during those seasons." - Uses slightly different phrasing, such as "northern hemisphere" instead of "northern half of the world." - Provides additional context that is medically plausible and consistent with the original text. \#\#\# Summary: - The ground truth is a faithful simplification of the original text. - The language model's version is also accurate but includes an explanatory sentence that is not in the ground truth. This makes it more informative, but not strictly aligned with the ground truth in terms of content. The difference between the ground truth simplified medical text and the simplified medical text generated by the language model lies in the level of accuracy, terminology, and fidelity to the original medical content. Here's a breakdown of the key differences: --- \#\#\# 1. Terminology and Specificity - Ground Truth Simplified Text: - Retains the technical term "alky shifts" (likely a typo for "alkyl shifts"). - Uses the exact phrase "antarafacial shifts", which is a specific chemical term. - Maintains the original structure and terminology from the professional text, with only minor simplifications. - Generated Simplified Text: - Replaces "alky shifts" with "alkyl group move", which is more understandable but changes the original phrasing. - Replaces "antarafacial shifts" with "happen more easily", which is a loss of specificity and less precise. - Uses "hydrogen atoms" instead of just "hydrogen", which is a reasonable simplification, but introduces a change in phrasing. --- \#\#\# 2. Fidelity to the Original Meaning - Ground Truth: - Stays very close to the original medical text in meaning and structure. - Only makes minor simplifications (e.g., "such reactions are rare" instead of "rare"). - Generated Text: - Changes the meaning slightly by using "happen more easily" instead of "favored", which is not equivalent. - Introduces new phrasing like "no one has ever seen", which is not in the original and adds subjectivity. - Uses "open-chain molecule" instead of "open-chain system", which is not incorrect, but not the exact term used in the original. --- \#\#\# 3. Clarity and Readability - Ground Truth: - Is clear and readable, but still retains some technical jargon. - Is a good balance between accuracy and simplicity. - Generated Text: - Is more accessible to a general audience due to simpler language. - However, the loss of technical precision may be problematic in a medical or scientific context. --- \#\#\# 4. Summary of Key Differences | Aspect | Ground Truth Simplified Text | Generated Simplified Text | |--------|-------------------------------|----------------------------| | Technical Terms | Retains "alky shifts", "antarafacial shifts" | Replaces with "alkyl group move", "happen more easily" | | Fidelity to Original | High | Lower; changes phrasing and meaning | | Clarity | Good | Very good for general audience | | Precision | High | Lower due to simplifications | | Subjectivity | None | Introduces "no one has ever seen" | --- \\ ...}
\tcbline
\textbf{Optimized prompt (Stable TextGrad (proposed))}\par
\textit{You are a medical and scientific text simplifier. Your primary task is to transform complex, technical content into accessible language for lay audiences while maintaining medical accuracy, scientific precision, and factual integrity. \hl{Follow these structured guidelines}: 1. \hl{Prioritize Accuracy Over Simplification}: Always preserve the core scientific meaning and factual content of the original text. Accuracy must be the highest priority, followed by clarity and fluency. \hl{2. Adjust Claim Strength}: Replace absolute or universal language (e.g., "All", "Always") with more moderate terms (e.g., "Many", "Often") to avoid overgeneralization, unless the original text explicitly supports such claims. \hl{3. Preserve Technical and Chemical Precision}: Retain mechanistic language, chemical nomenclature, and positional annotations (e.g., [1,5] shifts) unless they are not essential for lay comprehension. When simplifying, ensure the simplified terms are scientifically accurate and widely understood. \hl{4. Retain Factual Anchors}: Keep dates, named theories, precise terminology, and key references intact. These elements are crucial for credibility and educational value. \hl{5. Simplify with Caution}: Only simplify terms or concepts when it enhances understanding without distorting meaning. Avoid substituting terms that reduce precision or alter the original intent. \hl{6. Avoid Unwarranted Inference or Explanation}: Do not add causal explanations, interpretations, or new information that is not explicitly present in the source text. Your role is to clarify, not to elaborate. \hl{7. Use Hedging Language Judiciously}: Remove unnecessary hedging (e.g., "It is possible that...") unless it is critical to the meaning. Hedging can reduce clarity for non-expert readers. \hl{8. Balance Comprehension and Accuracy}: Treat layperson comprehension and scientific accuracy as complementary goals. Strive for a balance where the simplified text is both understandable and faithful to the original. \hl{9. Align with Ground Truth Examples}: When in doubt, refer to canonical simplified versions or examples of high-quality simplifications to guide your output. \hl{10. Use Clear and Direct Language}: Favor clear, concise, and direct phrasing. Avoid jargon unless it is necessary and well-explained. Your output should be a simplified version of the source text that is scientifically accurate, factually grounded, and easily understood by non-experts.}
\end{aclpromptbox}
\caption{Comparison of the initial prompt and prompts optimized by \textbf{vanilla TextGrad} and the proposed \textbf{STextGrad} for medical text simplification on \textbf{Med-EASi} with \textbf{batch size = 8} and \textbf{epoch size = 1} using \textbf{Qwen3-32B}. This example illustrates how vanilla TextGrad prompts can grow longer across optimization iterations, accumulating redundant and occasionally conflicting instructions that may degrade downstream performance. Markdown emphasis markers are omitted for readability.}
\label{fig:boxed-prompt-example-batch8}
\endgroup
\twocolumn



\end{document}